\documentclass[11pt,letterpaper]{aoe-arxiv/iei-arxiv/googledeepmind}
\usepackage[comma,numbers,sort,compress]{natbib}
\usepackage{aoe-arxiv/iei-arxiv/gdm-colors}
\hypersetup{colorlinks=true,citecolor=magenta,linkcolor=dmblue700,urlcolor=dmblue600}
\usepackage{tikz}
\usetikzlibrary{arrows.meta,calc,positioning}
\definecolor{figink}{HTML}{243247}
\definecolor{figmuted}{HTML}{657184}
\definecolor{figline}{HTML}{DCE2E9}
\definecolor{figblue}{HTML}{41658F}
\definecolor{figteal}{HTML}{287D78}
\definecolor{figorange}{HTML}{AD7838}
\definecolor{figpurple}{HTML}{776787}
\definecolor{figred}{HTML}{B75151}
\definecolor{figlight}{HTML}{F7F8FA}

\tikzset{
  paper/base/.style={font=\sffamily\fontsize{8.5}{10.5}\selectfont,text=figink},
  paper/title/.style={font=\sffamily\bfseries\fontsize{9.5}{11.5}\selectfont,text=figink,align=left},
  paper/label/.style={font=\sffamily\bfseries\fontsize{8.5}{10}\selectfont,text=figink,align=center},
  paper/small/.style={font=\sffamily\fontsize{7.5}{9}\selectfont,text=figmuted,align=center},
  paper/panel/.style={draw=figline,fill=white,rounded corners=2pt,line width=.45pt},
  paper/box/.style={font=\sffamily\fontsize{8.5}{10.5}\selectfont,draw=figline,fill=white,rounded corners=2pt,line width=.55pt,align=center,inner xsep=5pt,inner ysep=5pt,outer sep=1pt},
  paper/modelbox/.style={paper/box,draw=figblue!40,fill=figblue!4},
  paper/policybox/.style={paper/box,draw=figteal!40,fill=figteal!4},
  paper/realbox/.style={paper/box,draw=figorange!40,fill=figorange!5},
  paper/newnode/.style={paper/box,draw=figteal,fill=figteal,text=white},
  paper/flow/.style={-{Stealth[length=3.5pt,width=2.7pt]},draw=figmuted,line width=.7pt,rounded corners=2pt},
  paper/model/.style={paper/flow,draw=figblue},
  paper/policy/.style={paper/flow,draw=figteal},
  paper/real/.style={paper/flow,draw=figorange},
  paper/hypothesis/.style={paper/flow,dashed,draw=figpurple},
  pics/gripper/.style={code={
    \draw[draw=figmuted,line width=3pt,line cap=round] (0,.55)--(0,.16);
    \draw[draw=figink,line width=1.5pt] (-.24,0)--(-.24,.18)--(.24,.18)--(.24,0);
    \draw[draw=figink,line width=1.5pt] (-.24,0)--(-.24,-.17) (.24,0)--(.24,-.17);
  }},
  pics/camera/.style={code={
    \draw[fill=white,draw=figmuted,line width=.7pt,rounded corners=1pt] (-.22,-.12) rectangle (.22,.12);
    \draw[fill=figblue!15,draw=figblue,line width=.7pt] (0,0) circle (.065);
    \draw[draw=figmuted,line width=.6pt] (-.09,-.12)--(-.15,-.24) (.09,-.12)--(.15,-.24);
  }},
  pics/rope/.style={code={
    \draw[figblue,line width=3pt,line cap=round] (-.7,-.32) .. controls (.7,-.65) and (.75,.12) .. (0,0) .. controls (-.75,-.12) and (-.7,.65) .. (.7,.32);
  }},
  pics/pillar/.style={code={
    \draw[fill=figline!65,draw=figmuted,line width=.5pt] (-.16,-.22)--(-.16,.22) arc (180:0:.16 and .055)--(.16,-.22) arc (0:-180:.16 and .055);
    \draw[fill=figlight,draw=figmuted,line width=.5pt] (0,.22) ellipse (.16 and .055);
  }}
}

\newcommand{\papertitletext}{Act, Observe, Evolve:\texorpdfstring{\\}{ }Dynamics-Grounded Real2Sim2Real for Adaptive Deformable Manipulation}

\title{\papertitletext}

\author[1]{Jingchen Nie}
\author[1]{Ningyue Wang}
\author[1]{Rongjin Zheng}
\author[1]{Guangqi Jiang}
\author[1]{Yuxuan Xu}
\author[1]{Kunqi Xu}
\author[1]{Mengdi Xu}
\author[2]{Mingyu Ding}
\author[1]{Xueyan Zou}
\affil[1]{Tsinghua University}
\affil[2]{University of North Carolina at Chapel Hill}

\begin{abstract}
\bfseries\fontsize{9.7}{11.5}\selectfont
\vspace*{-10pt}
How can robots learn to manipulate complex deformable objects through scalable physical experimentation? Real-world trials are costly and difficult to reproduce, while simulation requires accurate predictions of object responses to new actions.

Our key insight is that object dynamics connects physical world modeling and manipulation policy learning. We introduce Act, Observe, Evolve (AOE), a dynamics-grounded Real2Sim2Real framework that enables AI agents to conduct physical experiments across both learning processes.

AOE combines structural priors with action-conditioned 4D supervision from real interactions to build reusable simulation assets. Agents test modeling assumptions through recorded action replay and conduct parallel experiments from shared simulation states to refine executable skills and manipulation policies.

Real-world feedback drives the co-evolution of models and policies. Measured object responses guide model refinement, while agents revisit challenging decisions in simulation to improve policies. In turn, policy experiments reveal which physical predictions matter most for subsequent decisions, guiding model calibration.

In simulated rope routing, agents with physical experimentation tools solve 7--8 of 8 development layouts after one revision, while those without solve none. Across four real-world manipulation tasks, one round of deployment feedback raises overall success from 69.2\% to 84.6\%.

\noindent Project website: {\hypersetup{urlcolor=blue}%
\ifPDFTeX\else
\fi
\url{https://tsingqingyun.github.io/AOE-Act-Observe-Evolve/}}.
\end{abstract}

\begin{document}
\maketitle
\par
\enlargethispage{1.25\baselineskip}
\noindent\begin{minipage}{\textwidth}
\centering
\includegraphics[width=\linewidth]{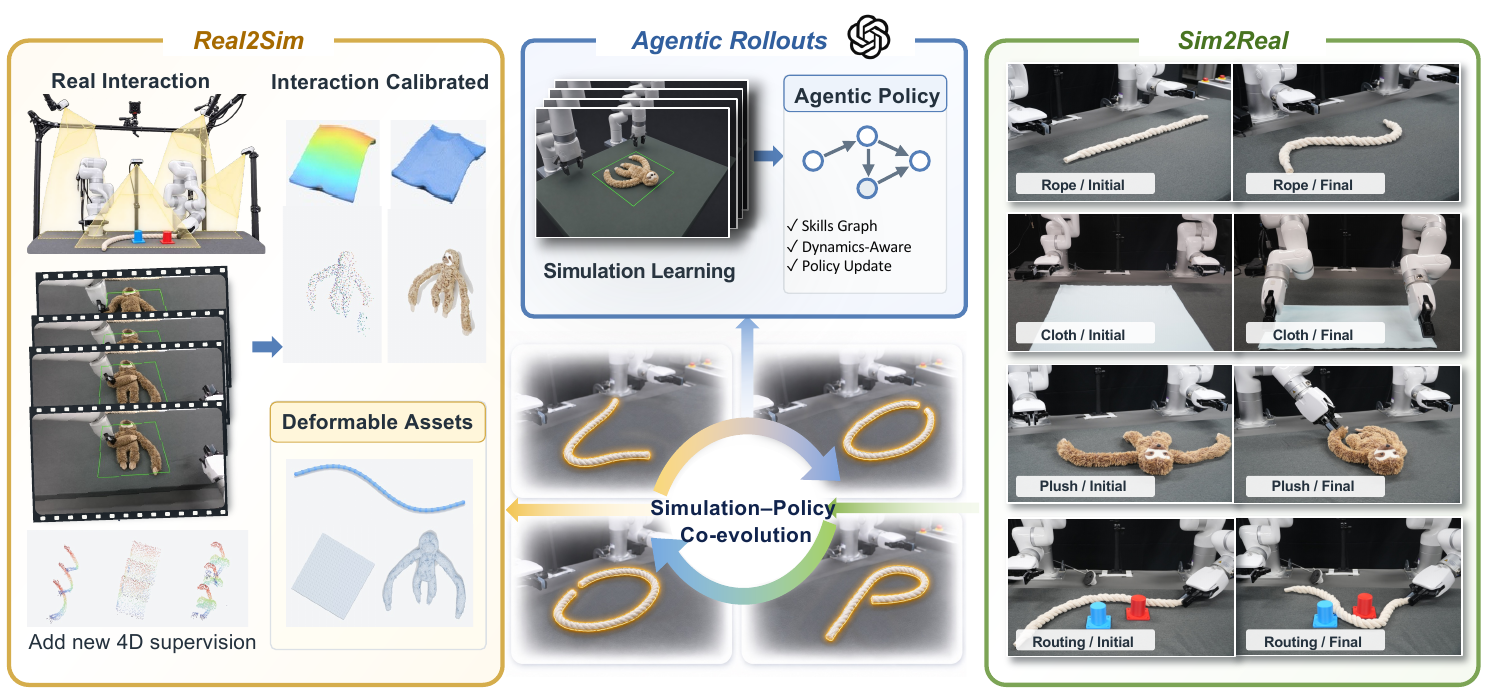}
\captionsetup{font=small,skip=4pt,hypcap=false}
\captionof{figure}{\textbf{Act, Observe, Evolve.} Real interactions calibrate deformable assets (left) for agentic policy learning in simulation (top center). Robot trials (right) provide feedback for model and policy revision (bottom center).}
\label{fig:system}
\label{fig:teaser}
\end{minipage}

\section{Introduction}
\label{sec:introduction}
Large foundation models such as GPT-6 Astra~\cite{gpt6astra} bring general capabilities, like coding and generation, to robotics, and the old boundary between reasoning and acting (System~1/2~\cite{system12}) is blurring. They still face latency and precision limits when controlling a robot directly~\cite{astra_policy_eval}. But they do not need to: they can plan, write, and revise how robot policies are trained~\cite{ma2024eureka,xiao2026enpire}. This motivates agentic systems that use interaction feedback to revise executable skills and manipulation strategies~\cite{chen2026gap,hu2026simex}.

Integrating the real environment into an agentic system can be done directly as Real2Real, as in real-world RL~\cite{realworld_rl}, or through the recently advanced Real2Sim2Real~\cite{torne2024rialto,zhang2026agenticr2s2r}. We take the second route because the agent can try many policies in simulation before touching the real robot. This reduces cost and interference in the real environment, allowing real trials to focus on validation and collecting new evidence. However, what an agent learns in simulation depends on how well the simulator captures the physical consequences of its actions. Improving a policy therefore also calls for improving the physical world in which it learns.

Deformable manipulation trials are difficult to repeat because shape and contact depend on prior handling~\cite{li2022diffcloth,zhang2025pgnd}. Different material parameters can also explain the same observed motion~\cite{kamaras2025distributional,streloke2026dloanything}. Building a simulation asset for a new object therefore requires choosing which deformation mechanisms matter for the task and which interactions can constrain them. These choices affect policy learning because the shape left by one skill determines which grasps the next skill can reach (Sec.~\ref{sec:graph}).
Deformable Real2Sim methods have advanced physical reconstruction~\cite{jiang2025phystwin}, interaction prediction~\cite{zhang2025pgnd,chen2026empm}, and simulation-ready asset generation~\cite{chen2026diaggen}. Agentic policy learning uses simulation feedback to refine executable robot programs~\cite{chen2026gap}, while sim-to-real methods address discrepancies in physical dynamics and perception through domain randomization~\cite{peng2018dynamicsrandomization}, physical calibration~\cite{chebotar2019simopt}, and observation alignment~\cite{zhang2025real}. These advances lead us to ask: \textbf{Can a robot improve not only its policy, but also the physical world model in which it learns that policy?} Our key observation is that real-world interactions provide two complementary forms of supervision: how the physical world responds to robot actions, and how effectively the robot acts within that world. Learning physics and learning policies are different problems, but each can inform the other.

We introduce \textbf{Act, Observe, Evolve} (AOE, Fig.~\ref{fig:teaser}), which turns interaction-calibrated physical assets into a persistent foundation for agentic policy learning. Each asset supports repeated simulation rollouts across manipulation conditions, carrying physical knowledge from limited real interactions into downstream skill and strategy learning. We use physics not only to simulate robot actions, but also to reason about their consequences, providing task-relevant object dynamics feedback for skill and graph refinement. Deployment returns two complementary signals: measured motion guides physical refinement, while execution outcomes guide policy improvement and identify challenging states for targeted simulation rehearsal. Model and policy updates are separately validated before returning to simulation, connecting physical modeling and robot behavior through a continuous Real2Sim2Real loop.

Our contributions are threefold:
\begin{itemize}
    \item \textbf{Interaction-Driven Deformable Real2Sim.} We introduce a general Real2Sim framework that combines physical priors with action-conditioned 4D supervision to construct simulation-ready deformable assets. By separating intrinsic physical properties from interaction-specific states, we identify and validate object dynamics across real interactions.
    \item \textbf{Dynamics-Guided Agentic Policy Learning.} We extend agentic policy learning with task-conditioned dynamics feedback and physical experimentation. By reasoning about how actions affect object states, task progress, and subsequent manipulation, agents refine executable skills and policy graphs through simulation.
    \item \textbf{Real-Feedback-Driven Dynamics--Policy Co-evolution.} We leverage real-world interactions as complementary learning signals for physical models and manipulation policies. Through factual replay and decision-state rehearsal, we validate and refine physical models while improving manipulation strategies, coupling both learning processes through real-world experience.
\end{itemize}

Together, these contributions establish a dynamics-grounded Real2Sim2Real framework for adaptive deformable manipulation.

\section{Related Work}
\label{sec:related_work}

\begin{table*}[t]
\centering\small
\setlength{\tabcolsep}{2pt}
\renewcommand{\arraystretch}{1.12}
\newcommand{\scopeyes}{\textcolor{ForestGreen}{\ding{52}}}
\newcommand{\scopeno}{\textcolor{BrickRed}{\ding{56}}}
\caption{\textbf{Comparison of physical modeling, agentic learning, and real-world adaptation.}}
\label{tab:positioning}
\begin{tabular*}{\textwidth}{@{\extracolsep{\fill}}lccccccc@{}}
\toprule
& \multicolumn{2}{c}{\textbf{Real2Sim}}
& \multicolumn{2}{c}{\textbf{Agentic Learning}}
& \multicolumn{3}{c}{\textbf{Co-evolution}} \\
\cmidrule(lr){2-3}\cmidrule(lr){4-5}\cmidrule(lr){6-8}
\textbf{Method}
& \shortstack{\textbf{Action-}\\\textbf{Conditioned 4D}\\\textbf{Supervision}}
& \shortstack{\textbf{Engine-native}\\\textbf{Deformable}\\\textbf{Assets}}
& \shortstack{\textbf{Agentic Policy}\\\textbf{Learning}}
& \shortstack{\textbf{Dynamics}\\\textbf{Feedback}}
& \shortstack{\textbf{Model}\\\textbf{Evolve}}
& \shortstack{\textbf{Policy}\\\textbf{Evolve}}
& \shortstack{\textbf{Real-state}\\\textbf{Rehearsal}} \\
\midrule
PhysTwin~\cite{jiang2025phystwin} & \scopeyes & \scopeno & \scopeno & \scopeno & \scopeno & \scopeno & \scopeno \\
PGND~\cite{zhang2025pgnd} & \scopeyes & \scopeno & \scopeno & \scopeno & \scopeno & \scopeno & \scopeno \\
EMPM~\cite{chen2026empm} & \scopeyes & \scopeno & \scopeno & \scopeno & \scopeyes & \scopeno & \scopeno \\
DiagGen~\cite{chen2026diaggen} & \scopeno & \scopeyes & \scopeno & \scopeno & \scopeno & \scopeno & \scopeno \\
Agentic Real2Sim~\cite{chen2026agenticreal2sim} & \scopeyes & \scopeno & \scopeno & \scopeno & \scopeno & \scopeno & \scopeno \\
Real2Sim Eval~\cite{zhang2025real} & \scopeyes & \scopeno & \scopeno & \scopeno & \scopeno & \scopeno & \scopeno \\
RoboSimStudio~\cite{chen2026robosimstudio} & \scopeno & \scopeyes & \scopeyes & \scopeyes & \scopeyes & \scopeno & \scopeno \\
GaP~\cite{chen2026gap} & \scopeno & \scopeno & \scopeyes & \scopeyes & \scopeno & \scopeno & \scopeno \\
ENPIRE~\cite{xiao2026enpire} & \scopeno & \scopeno & \scopeyes & \scopeyes & \scopeno & \scopeyes & \scopeno \\
Recova~\cite{liu2026recova} & \scopeno & \scopeno & \scopeyes & \scopeno & \scopeno & \scopeyes & \scopeno \\
SimEX~\cite{hu2026simex} & \scopeno & \scopeno & \scopeyes & \scopeyes & \scopeyes & \scopeyes & \scopeyes \\
\midrule
\rowcolor{black!6}
\textbf{Ours} & \scopeyes & \scopeyes & \scopeyes & \scopeyes & \scopeyes & \scopeyes & \scopeyes \\
\bottomrule
\end{tabular*}
\par\smallskip
{\raggedright\footnotesize \scopeyes\ Reported. \scopeno\ Not established in the cited work.
4D supervision pairs an observed action with the resulting 3D motion over time. An engine-native deformable asset is a model produced by the method whose deformation and contact dynamics are simulated directly by a general-purpose physics engine.
Dynamics feedback uses action-level motion or contact evidence to refine a policy. Co-evolution columns track model or policy updates from new physical trials and simulated rehearsal from reconstructed deployment states.\par}
\end{table*}

\noindent\textbf{Deformable Real2Sim and physical world modeling.}
Differentiable simulators relate object motion to material and contact parameters~\cite{hu2020difftaichi,li2022diffcloth}, which DiffCloud and DiffCP identify from measured deformation~\cite{sundaresan2022diffcloud,zheng2024diffcp}. Active probing reveals task-relevant properties~\cite{liang2020activeexploration} and can inform subsequent rope trajectories~\cite{jakobsson2026wiggle}. Learned representations capture object configurations and their changes under interaction~\cite{zhang2026worldstring,zhang2025pgnd,kim2026egophys,patel2026pgrd,huang2026soma}. PhysTwin uses reconstructed deformables for prediction and robot planning~\cite{jiang2025phystwin}, and EMPM updates material estimates from new observations~\cite{chen2026empm}. For downstream policy learning, an asset must support repeated resets and manipulation under new actions. DiagGen repairs generated assets through simulated probes~\cite{chen2026diaggen}, RoboSimStudio exposes solver and contact settings for refinement~\cite{chen2026robosimstudio}, and Agentic Real2Sim converts recorded interactions into executable episodes for policy training and evaluation~\cite{chen2026agenticreal2sim}. We fit shared material parameters across real interactions with the same object, check predictions on separate recordings, and reuse the calibrated asset to rehearse policy-selected grasps, motions, and releases. Table~\ref{tab:positioning} compares the scope of related methods across modeling, policy learning, and adaptation.

\noindent\textbf{Simulation-based agentic robot learning.}
Benchmarks provide repeatable deformable manipulation tasks for learning and evaluating control~\cite{lin2021softgym,huang2021plasticinelab,chen2023daxbench,cao2026dlolab}, and demonstrations support policy learning~\cite{zhao2023act,chi2023diffusionpolicy,black2025pi0}, trajectory generation~\cite{mandlekar2023mimicgen}, and goal-conditioned robot and object motion learning~\cite{singh2026defflow}. Language models generate tasks~\cite{wang2024gensim,wang2024robogen}, design rewards~\cite{ma2024eureka}, and write experts whose demonstrations train visuomotor policies~\cite{zhang2026agenticr2s2r}. Language-conditioned control spans skill selection~\cite{ichter2023saycan}, spatial planning and motion control~\cite{huang2023voxposer,jing2026tempovla}, and executable code~\cite{liang2022codeaspolicies}. Environment feedback can guide replanning or explain why an execution failed~\cite{huang2022innermonologue,liu2023reflect}. GaP revises executable graphs through simulation rehearsal~\cite{chen2026gap}, and ASL shows that an agent may diagnose a failure and still choose an ineffective edit~\cite{chen2026asl}. In deformable manipulation, a completed motion can move the next grasp out of reach or undo progress after release. We link these physical consequences to the skill that produced them, compare alternatives from a common decision state, and evaluate their effects on later skills in full-task rehearsals.

\noindent\textbf{Sim-to-real transfer and real-world adaptation.}
Dynamics randomization broadens training conditions~\cite{peng2018dynamicsrandomization}. SimOpt and BayesSim use real trajectories to constrain physical parameter ranges~\cite{chebotar2019simopt,ramos2019bayessim}, and inferred parameter distributions can specialize training for a particular rope~\cite{kamaras2025distributional}. Other approaches update visual priors through physical interaction~\cite{wang2026phys2real} or tune simulation for task performance~\cite{ren2023adaptsim}. Visual randomization~\cite{tobin2017domainrandomization} and scene reconstruction~\cite{torne2024rialto,jiang2025gsworld,zhang2025real} address perception differences between simulation and hardware. Point-cloud policies and cloth dynamics inferred from visible material connections provide geometric routes to transfer~\cite{qin2023dexpoint,lin2022vcd}. Robot experience guides policy and program revision in ENPIRE and ACE-CaP~\cite{xiao2026enpire,team2026acecap}. RecoveryChaining learns local recovery policies~\cite{vats2025recoverychaining}, and Recova tests recovery programs in a reconstructed scene before refining policies on hardware~\cite{liu2026recova}. SimEX uses physical trials to correct a simulator and then screen repairs to a robot toolbox~\cite{hu2026simex}. In AOE, factual replay compares predicted and observed deformation under the same measured robot action. The agent restores the object configuration and active grasps at a recorded decision state on the selected model to rehearse alternative continuations, even when the evidence supports retaining the current asset.

\begingroup
\setlength{\parskip}{0.3\baselineskip}
\widowpenalty=10000
\clubpenalty=10000
\titlespacing*{\subsection}{0pt}{1.8ex plus .3ex minus .2ex}{2pt}
\titlespacing*{\paragraph}{0pt}{.8ex plus .2ex minus .15ex}{1em}
\section{Method}
\label{sec:method}

\textbf{Act, Observe, Evolve} (AOE, Fig.~\ref{fig:method}) enables \emph{scalable physical experimentation} by learning reusable object dynamics models and leveraging them for agentic policy learning.

\begin{figure*}[!tb]
\centering
\includegraphics[width=\textwidth]{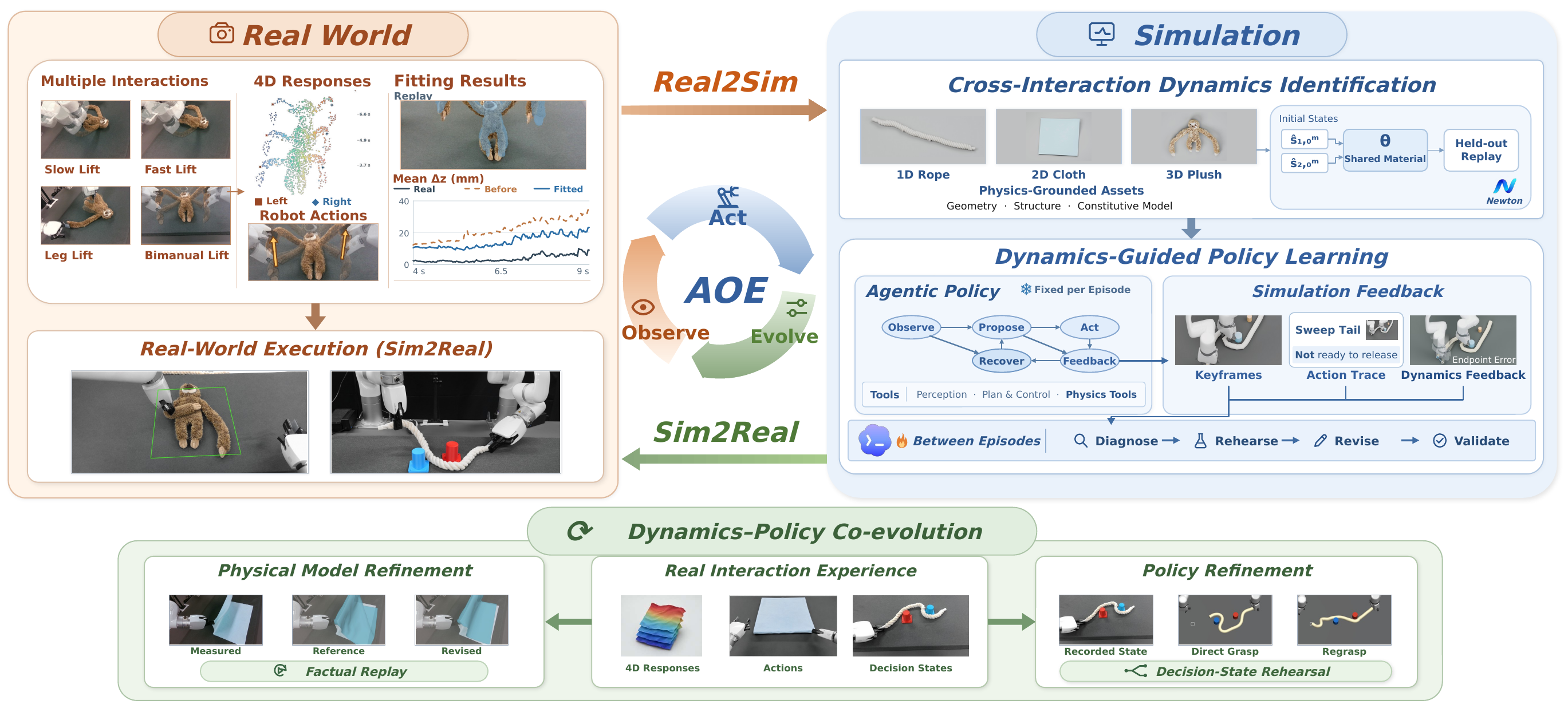}
\caption{\textbf{Framework overview.} Measured robot actions drive Newton rollouts and multi-view RGB-D tracks supervise material identification across representations. The top row shows the 1D, 2D, and 3D assets used in our experiments. The policy graph stays fixed during execution. Between rehearsals, the agent uses action-aligned keyframes and dynamics feedback to revise skills and graph transitions. Real execution guides asset, skill, and graph updates for renewed simulation learning.}
\label{fig:method}
\end{figure*}

\subsection{Interaction-Calibrated Physical Modeling}
\label{sec:assets}

We fit a single model $s_{t+1}=F_m(s_t,a_t)$ across robot motions $a_t$. Estimating each initial state separately lets us reuse $m$ across changes in shape, support, and grasp.

\paragraph{Physical asset construction.}
We recover metric geometry from calibrated RGB-D and specify how parts connect and move relative to one another. We represent the asset as
\begin{equation}
\mathcal A=(\mathcal G,M_d,\theta,\mathcal C,H).
\end{equation}
Model $m$ specifies reference geometry and connectivity $\mathcal G$, mechanics $M_d$ on a $d$-dimensional material domain, shared material parameters $\theta$, and contact and grasp rules $\mathcal C$. The map $H$ converts simulated states to observable geometry.

We model ropes as connected rods with finite contact radii, twist, and Dahl hysteresis to capture bending history. For sheets, we use triangular meshes with membrane elasticity and optional bending across edges. The two walls of the Deform360 umbrella sleeve~\cite{li2026deform360} share seams but can separate at the opening (Appendix~\ref{sec:appendix_umbrella}). For plush, we register a Meshy surface to RGB-D and tetrahedralize it with DiagGen~\cite{chen2026diaggen} to model the skin and filling as a stable Neo-Hookean solid.

\paragraph{Interaction-driven system identification.}
We vary grasp location to probe how deformation propagates. To distinguish elastic and dissipative effects, we compare slow and fast lifts along the same nominal path. With geometry and mass fixed, the shape during a subsequent hold constrains stiffness, while motion lag and decay inform damping. We synchronize gripper motion and grasp events with multi-view RGB-D and bind each 3D track to a material location at initialization. Visibility, segmentation, and depth checks determine which samples enter the fit (Appendix~\ref{sec:appendix_assets}).

For rollout $i$, we use the same observation and action prefix for all models. We estimate each model's initial state, including shape, velocity, grasp and support conditions, and any bending history. We then drive the simulation with measured motion and reserve subsequent observations for scoring.
\begin{equation}
\begin{aligned}
\hat s_{i,0}^m &= \operatorname{EstimateState}
  \bigl(m,o_i^{\mathrm{pre}},a_i^{\mathrm{real,pre}}\bigr),\\
\hat y_{i,t}^m &= H_i\!\left(\operatorname{Rollout}
  \bigl(m,\hat s_{i,0}^m,a_i^{\mathrm{real}}\bigr)_t\right).
\end{aligned}
\end{equation}
Here $H_i$ reads the tracked material locations. Holding geometry, constitutive model, and contact rules fixed, we fit one $\theta$ across recordings $\mathcal I$. We group clips $C_k$ by recording $k$ and minimize
\begin{equation}
J_{\mathcal I}(m)=
\frac{1}{|\mathcal I|}\sum_{k\in\mathcal I}\frac{1}{Z_k}
\sum_{i\in C_k}\sum_{t,p}w_{i,t,p}\,\rho\!\left(\lVert r_{i,t,p}^m\rVert_2\right).
\label{eq:calibration}
\end{equation}
For point $p$ at time $t$, $r_{i,t,p}^m$ compares predicted and measured positions or displacements from the initial frame. We apply a robust penalty $\rho$ and balance views and frames with visibility weights $w_{i,t,p}$ totaling $Z_k$ per recording. We optimize positive coefficients in log space and use validation recordings to select the model (Sec.~\ref{sec:exp_e1}).

\paragraph{Agent-assisted model refinement.}
When a discrepancy persists across material settings, the agent locates where and when it first appears. If slip at the gripper precedes an error at the far end, the agent can test a fixed grasp under identical motion and material parameters.

To address intersections between the sleeve walls, we reconstruct the cavity from the first depth frame and reinforce the V-shaped rim and seams without changing mesh connectivity. We adjust bending, initial loading, grasps, and contact before refitting $\theta$. On validation recordings, we combine tracking, visible depth, and bidirectional contour errors as $0.50\,T/T_0+0.25\,D/D_0+0.25\,C/C_0$, with the initial flat sleeve as reference. We check wall intersections separately in sampled frames.

\subsection{Dynamics-Guided Agentic Policy Learning}
\label{sec:graph}

We simulate the calibrated asset with Newton~\cite{newtonphysics} in RoboSimStudio~\cite{chen2026robosimstudio}. The agent can reset this asset to test how a grasp, path, or release time affects subsequent skills. Within each episode, a fixed GaP~\cite{chen2026gap} policy graph $G=(V,E)$ controls observation, planning, execution, verification, and recovery. Between episodes, the learning agent inspects how the object responded, tests alternative actions, and revises the graph.

\paragraph{Dynamics feedback.}
To link a decision to its effects, we augment the ASL~\cite{chen2026asl} trace with material motion $\mathcal M_j(t)$ and task features $\Phi_g(X_t)$. In simulation, the agent can follow individual material points even under occlusion and relate their motion to progress toward goal $g$.

At visit $j$ to node $v_j$, the requested skill $a_j^{\mathrm{req}}$ may span many physical steps or be rejected before motion begins. We record its execution status $\eta_j$ and pair both measurements at available event times $t\in\mathcal E_j$, including skill onset, grasp, release, withdrawal, and settling.
\begin{equation}
\mathcal F_j=\Bigl(v_j,a_j^{\mathrm{req}},\eta_j,
  \bigl\{(\mathcal M_j(t),\Phi_g(X_t))\bigr\}_{t\in\mathcal E_j}\Bigr).
\label{eq:node_feedback}
\end{equation}
We track the grasped region and those the skill should move or protect. For each, $\mathcal M_j(t)$ records centroid motion and the RMS, 95th percentile, and maximum point displacement since skill onset.

Task features $\Phi_g(X_t)$ include signed margins and discrete relations computed from the observed or simulated state $X_t$. As a rope slides past a pillar, the segment that determines clearance can change even when the gripper holds the same point.

To assess stability, we follow each relation present in the last held frame through release and settling. It counts as preserved only if it holds at every required sample. Missing samples leave the check unresolved. For Cloth, this separates misalignment at placement from slippage after release.

\paragraph{Agent-driven physical experimentation.}
The agent uses \emph{physical inspection} to trace a change in a task feature to a region and event in the recorded episode. It then proposes an intervention and uses \emph{physical prediction} to simulate its consequences. The hypothesis determines the endpoint. To test whether a pull creates space for the next grasp, the agent attempts that grasp with and without the pull. To test whether a lower release height reduces drift, it simulates both placements through withdrawal and the same settling interval.

We scale these \emph{counterfactual experiments} across candidate actions and initial layouts. For each layout, the agent chooses a reference execution and saves the state before the first action it changes. All branches inherit the same physical state, active grasps, controller and tracking state, graph node, and observation history. This lets the agent test multiple continuations after executing the common prefix once. Repeating the comparison across layouts reveals when an intervention helps and when it disrupts an earlier success.

\paragraph{Policy evolution.}
The agent uses these comparisons to edit skill parameters, action order, or transition conditions while keeping its network weights fixed. It can inspect occluded material points during training, but every deployed decision must depend on observations $o_t$, robot state, and execution outcomes. For instance, if the agent traces a placement error to recoil after release, it can add a new observation after withdrawal and trigger a corrective grasp based on the visible endpoint's position and height.

Local comparisons guide which edits to try. We run each revised graph from the beginning to check whether it reaches the intended state and invokes the branch when needed. We select the graph by full-episode success across development starts and freeze it for separate tests (Appendix~\ref{sec:appendix_agent_protocol}).

\subsection{Model--Policy Co-evolution through Real-World Feedback}
\label{sec:adaptation}

The policy may encounter contacts and deformations poorly represented in the original calibration data. Simulation and hardware share task coordinates and skills. The frozen graph records observations, commands, measured motion, grasps, and execution outcomes in $h_t^{\mathrm{real}}$. We use this history to replay what the robot did and rehearse what it could have done.

\paragraph{Factual replay.}
For each executed window $w=[t,u]$, we initialize all candidate models from the same real history up to $t$ and replay the measured motion. For a continuous feature $\phi$ in $\Phi_g$ (Eq.~\eqref{eq:node_feedback}), the signed error in the predicted change is
\begin{equation}
\begin{aligned}
e_w(m)={}&\bigl(\hat\phi_u^m-\hat\phi_t^m\bigr)\\
 &-\bigl(\phi_u^{\mathrm{real}}-\phi_t^{\mathrm{real}}\bigr).
\end{aligned}
\label{eq:action_response}
\end{equation}
Constant offsets cancel in $e_w$, so we also inspect both endpoint errors. We use the measured responses alongside the original interactions to refit the model. When available, a separate recording tests whether the revision generalizes beyond the window.

\paragraph{Decision-state rehearsal.}
A rejected plan supplies no motion for replay, but it identifies a decision to revisit. At time $\tau$, we estimate the physical state from the recorded history and restore active grasps $b_\tau$, achieved conditions $c_\tau$, and goal $g$. We fix a candidate model and compare continuations $G'$ from this common start.
\begin{equation}
\begin{aligned}
z_\tau^m &= \bigl(\hat s_\tau^m(h_\tau^{\mathrm{real}}),b_\tau,c_\tau,g,h_\tau^{\mathrm{real}}\bigr),\\
\hat\xi_{\tau:T}^{G'} &= \operatorname{Rollout}(m,z_\tau^m,G').
\end{aligned}
\label{eq:decision_rehearsal}
\end{equation}
These comparisons depend on the reconstruction because internal stress and contact history can be partially hidden. We branch before a risky action to test prevention or after an impasse to test recovery. We verify promising edits from full-task starts (Fig.~\ref{fig:feedback_repair}).

\paragraph{Policy-guided model identification.}
We use the frequency with which an alternative rescues a failed execution to weight the corresponding measured response in the next fit. In rope routing, this response is the change in clearance during an executed motion.

For each clearance window $w\in\mathcal W$, let $n_w$ count development layouts where the reference continuation fails and an alternative succeeds from the same saved state. Both branches must satisfy contact constraints and first differ at the action in $w$ or the immediately following decision. Each of the $N$ layouts contributes at most once per window. The weighted clearance error is
\[
\alpha_w=1+\frac{n_w}{N},\qquad
E_{\mathrm{clr}}(m)=
\frac{\sum_{w\in\mathcal W}\alpha_w\,\overline{|e_w(m)|}}
     {\sum_{w\in\mathcal W}\alpha_w}.
\]
The bar denotes the mean over repeated replays. We add $(E_{\mathrm{vis}}+E_{\mathrm{clr}}+E_{\mathrm{ht}})/3$ to the mean robust position error on the original interactions. Here $E_{\mathrm{vis}}$ measures position error at visible free points and $E_{\mathrm{ht}}$ measures post-action height error. All four errors are in millimeters.

We fix the weights before fitting to measured responses. Appendix~\ref{sec:policy_guided_selection} shows how weighting changed model selection in a separate white-rope study. We assess models by prediction error across interactions and policies by full-task success, so we can adopt either revision independently (Sec.~\ref{sec:exp_e3}).
\par\endgroup

\begingroup
\newenvironment{experimentdisplay}[1]
  {\par\medskip\noindent\begin{minipage}{\linewidth}\captionsetup{type=#1,hypcap=false}}
  {\end{minipage}\par\medskip}
\renewenvironment{table}[1][]{\begin{experimentdisplay}{table}}{\end{experimentdisplay}}
\renewenvironment{table*}[1][]{\begin{experimentdisplay}{table}}{\end{experimentdisplay}}
\renewenvironment{figure}[1][]{\begin{experimentdisplay}{figure}}{\end{experimentdisplay}}
\renewenvironment{figure*}[1][]{\begin{experimentdisplay}{figure}}{\end{experimentdisplay}}
\section{Experiments}
\label{sec:experiments}
We ask three questions about scalable physical experimentation. Can a model calibrated from a few real interactions predict how an object responds to new actions (E1)? How does an agent use that model to design experiments and revise a policy (E2)? How can experience on the robot guide the next round of model and policy refinement (E3)?

\noindent\textbf{Experimental setup.}
We record robot actions and surface motion with two 7-DoF arms and four synchronized RGB-D cameras. Newton simulates two ropes as rods, cloth as a sheet, and plush as a solid (Sec.~\ref{sec:assets}). Rope S shaping, two-obstacle Routing, single-fold Cloth, and Plush placement have task-specific geometry and release criteria. At test time, policies can observe, branch, and recover with fixed programs and physical parameters.

\subsection{Interaction-Calibrated Physical Modeling}
\label{sec:exp_e1}

\noindent\textbf{Learning Predictive Physical Models.}
We assign four interactions per object to training, one to validation, and one to testing (Table~\ref{tab:appendix_asset_configuration}). We fit one set of material coefficients per object, initialize each rollout from the opening frames, and replay measured actions without state corrections. For Cloth, we hold the material fixed and select cloth--pad friction on 153 frames from three stable-grasp clips (EP13 and EP15). We evaluate Rope and Plush on held-out recordings and Cloth on the full EP16 validation sequence used to compare contact and solver settings.

Table~\ref{tab:e1_modeling} compares our assets with their initial configurations, PhysTwin~\cite{jiang2025phystwin}, PGND~\cite{zhang2025pgnd}, and EMPM~\cite{chen2026empm}. Chamfer distance (CD) measures surface agreement, mean absolute error (MAE) measures pointwise tracking error, and IoU measures silhouette overlap. Late CD covers the final 30\% of each rollout.

\begin{table*}[t]
\centering\small
\setlength{\tabcolsep}{3pt}\renewcommand{\arraystretch}{1.15}
\caption{\textbf{Real2Sim Reconstruction and Interaction Evaluation.} CD and MAE are in millimeters. Late CD covers the final 30\%. Bold marks the best motion metric per object, including ties. Shaded rows show our assets; blue $\downarrow$ superscripts highlight relative Evaluation CD reductions from the initial asset. Time denotes approximate recorded preparation/calibration time.}
\label{tab:e1_modeling}
\begin{tabularx}{\textwidth}{l >{\raggedright\arraybackslash}X c c c c c c c}
\toprule
\textbf{Object} & \textbf{Method}
& \shortstack{\textbf{Replay}\\\textbf{CD}\\(mm) $\downarrow$}
& \shortstack{\textbf{Replay}\\\textbf{MAE}\\(mm) $\downarrow$}
& \shortstack{\textbf{Evaluation}\\\textbf{CD}\\(mm) $\downarrow$}
& \shortstack{\textbf{Evaluation}\\\textbf{MAE}\\(mm) $\downarrow$}
& \shortstack{\textbf{Late}\\\textbf{CD}\\(mm) $\downarrow$}
& \shortstack{\textbf{Evaluation}\\\textbf{IoU}\\$\uparrow$}
& \shortstack{\textbf{Recorded}\\\textbf{time}\\(h) $\downarrow$} \\
\midrule
Rope & Default Asset & 12.65 & 17.08 & 10.83 & 15.32 & 11.75 & 0.417 & $\approx 0.0015$ \\
& PhysTwin~\cite{jiang2025phystwin} & 11.70 & 15.69 & 11.46 & 14.94 & 11.19 & \textbf{0.580} & $\approx 1.92$ \\
& PGND~\cite{zhang2025pgnd} & 11.35 & 16.20 & 22.80 & 30.42 & 38.06 & 0.367 & $\approx 7.02$ \\
& EMPM~\cite{chen2026empm} & 14.51 & 19.71 & 11.00 & 14.21 & 14.40 & 0.474 & $\approx 2.04$ \\
\rowcolor{black!5}
& \textbf{Ours} & \textbf{10.65} & \textbf{14.31} & \textbf{9.67}\textsuperscript{\textcolor{blue!70!black}{$\downarrow10.7\%$}} & \textbf{13.57} & \textbf{10.37} & 0.423 & $\approx 0.40$ \\
\midrule
Cloth & Default Asset & 19.17 & 27.29 & 93.00 & 177.17 & 107.17 & 0.558 & $\approx 0.0016$ \\
& PhysTwin & \textbf{16.91} & \textbf{22.39} & 24.47 & 32.79 & 24.70 & \textbf{0.857} & $\approx 0.43$ \\
& PGND & 59.71 & 81.66 & 25.32 & 36.50 & 23.64 & 0.786 & $\approx 4.89$ \\
& EMPM & 19.64 & 24.43 & \textbf{23.71} & \textbf{30.50} & \textbf{20.88} & 0.816 & $\approx 2.26$ \\
\rowcolor{black!5}
& \textbf{Ours} & 19.21 & 24.97 & 29.12\textsuperscript{\textcolor{blue!70!black}{$\downarrow68.7\%$}} & 39.48 & 24.84 & 0.850 & $\approx 0.17$ \\
\midrule
Plush & Generated Asset & \textbf{13.07} & \textbf{19.26} & \textbf{13.89} & \textbf{23.13} & \textbf{14.85} & 0.606 & $\approx 0.10$ \\
& PhysTwin & 15.37 & 23.08 & 18.35 & 29.56 & 20.30 & \textbf{0.611} & $\approx 2.54$ \\
& PGND & 18.22 & 28.33 & 29.50 & 60.87 & 35.26 & 0.418 & $\approx 7.62$ \\
& EMPM & 19.26 & 30.37 & 18.09 & 30.42 & 15.83 & 0.521 & $\approx 1.43$ \\
\rowcolor{black!5}
& \textbf{Ours} & 13.13 & 19.36 & \textbf{13.89} & \textbf{23.13} & \textbf{14.85} & 0.606 & $\approx 0.10$ \\
\bottomrule
\end{tabularx}
\end{table*}

Calibration reduces held-out Rope CD from 10.83 to 9.67\,mm (10.7\%), the lowest among the methods compared. On Cloth, validation CD falls from 93.00 to 29.12\,mm (68.7\%). The generated and calibrated Plush assets both reach 13.89\,mm on the held-out interaction. Preparing and calibrating the reusable Rope and Cloth assets took about 24 and 10 minutes, respectively, compared with 115 and 26 minutes for PhysTwin.

\begin{figure}[!htb]
\centering
\includegraphics[width=\linewidth]{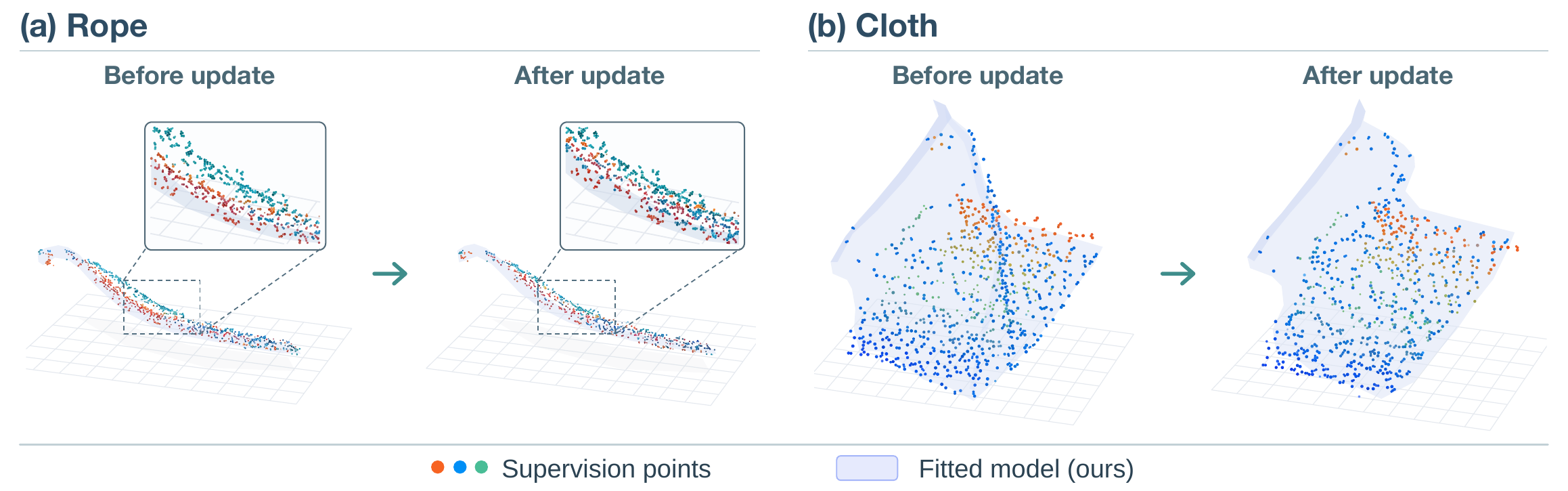}
\caption{\textbf{Interaction-based model refinement.} Rope (a) and Cloth (b), each shown before and after updating the physical model. Colored points show real-interaction supervision; translucent geometry shows the fitted model. Insets highlight local Rope alignment.}
\label{fig:real2sim_model_update}
\end{figure}

Figure~\ref{fig:real2sim_model_update} shows the alignment with observed motion. Material fitting alone improves held-out tracking on both ropes but has little effect on Cloth, where the full calibration also refines contact (see Appendix~\ref{sec:appendix_e1} for material sensitivity and contact ablations).

\noindent\textbf{Improving Physical Models through Structural Revision.}
An umbrella sleeve has two walls joined at the seams and free to separate at the opening. We replay the same fixed-grasp lifts to compare system identification (SysID) with agent-assisted model revision (Sec.~\ref{sec:assets}). SysID fits material parameters with geometry and contact rules fixed. The revision reconstructs the cavity, reinforces the V-shaped rim and seams, and adjusts bending, initial loading, grasps and contact.

\noindent\begin{minipage}{\linewidth}
\centering
\includegraphics[width=.94\linewidth]{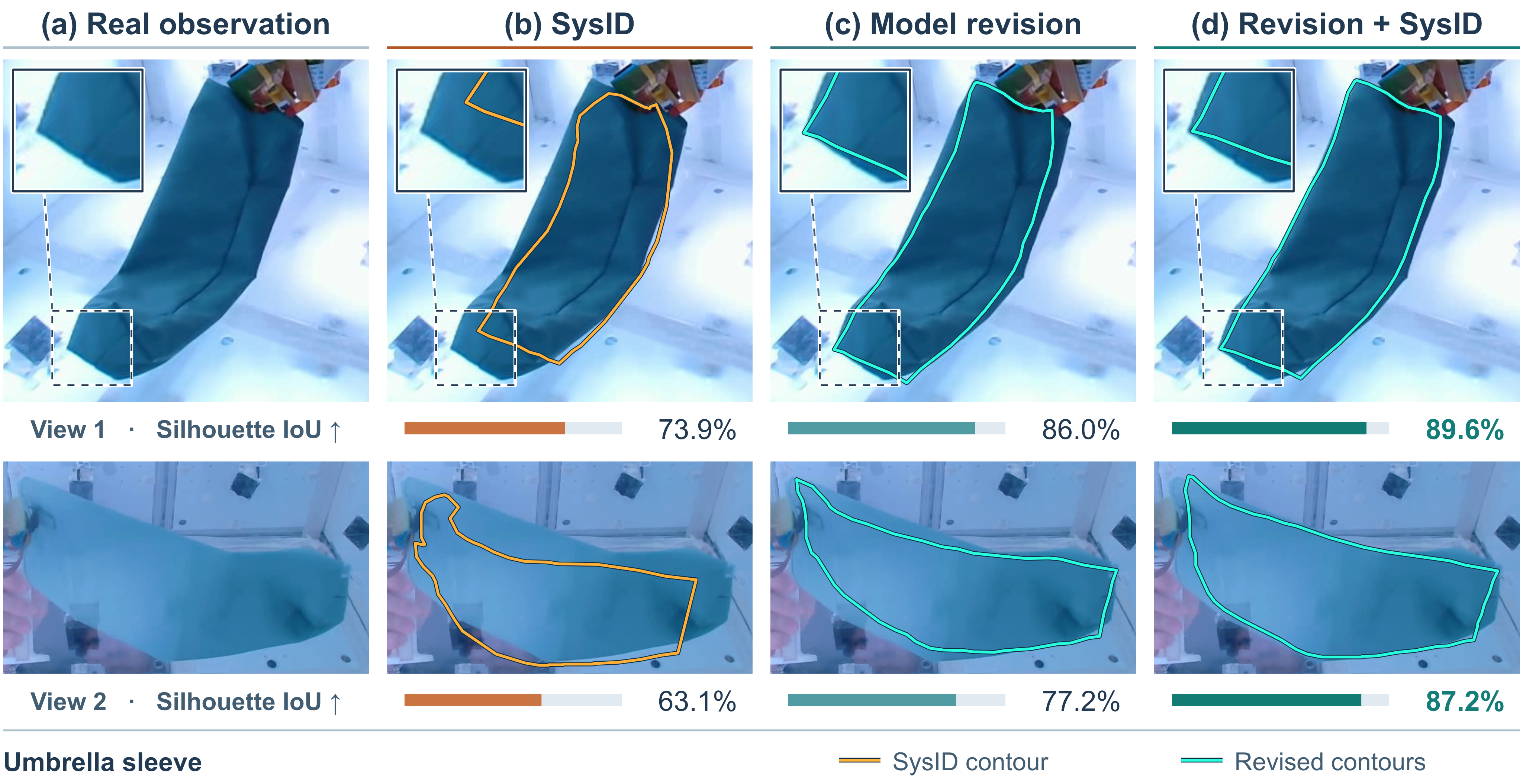}
\captionsetup{font=small,skip=4pt,hypcap=false}
\captionof{figure}{\textbf{Umbrella sleeve revision in two camera views.} Colored contours overlay the simulated sleeve on real observations. Insets highlight the lower edge. Percentages report silhouette IoU for each view.}
\label{fig:umbrella_sleeve_revision}
\end{minipage}

\noindent\begin{minipage}{\linewidth}
\captionsetup{type=table,skip=4pt,hypcap=false}
\centering\small
\caption{\textbf{Umbrella sleeve revision with and without system identification (SysID).} Errors use validation lifts EP3 and EP8. We count frames with self-intersections across eight replayed lifts for the two fitted models only.}
\label{tab:sleeve_revision}
\setlength{\tabcolsep}{3pt}
\renewcommand{\arraystretch}{1.12}
\begin{tabular*}{\linewidth}{@{\extracolsep{\fill}}lccccc@{}}
\toprule
& \multicolumn{4}{c}{Validation error $\downarrow$} & Self-intersections\\
\cmidrule(lr){2-5}
Configuration & Joint score & Tracking (mm) & Depth (mm) & Contour (px) & Frames $\downarrow$ \\
\midrule
Initial & 1.0000 & 23.93 & 12.48 & 11.86 & --- \\
Initial + SysID & 0.8223 & 17.60 & 12.05 & 10.10 & 23/154 (14.9\%) \\
Revised & 0.6797 & 12.20 & 10.48 & 10.19 & --- \\
Revised + SysID & \textbf{0.5916} & \textbf{11.00} & \textbf{8.63} & \textbf{8.96} & \textbf{0/154 (0.0\%)} \\
\bottomrule
\end{tabular*}
\end{minipage}

The revised model follows the lower edge more closely in both views (Fig.~\ref{fig:umbrella_sleeve_revision}). Even before refitting, it reduces tracking error from 17.60 to 12.20\,mm relative to the original model with SysID (Table~\ref{tab:sleeve_revision}). With both models fitted, revision reduces tracking error by 37.5\% to 11.00\,mm and the joint score by 28.1\%. The walls intersect in $23/154$ sampled frames with the fitted original and $0/154$ with the fitted revision. Table~\ref{tab:appendix_umbrella} reports held-out lifts for the earlier open-rim asset.

\subsection{Dynamics-Guided Agentic Policy Learning}
\label{sec:exp_e2}

In E1, we replayed recorded actions to test the model. Here, the agent uses the model to test alternative actions from the same state and trace their effects on the next skill.

\noindent\textbf{Policy Learning and Generalization.}
On the same calibrated assets, AOE's initial policies (R0) achieved 88.5\% in-distribution (ID) and 51.9\% out-of-distribution (OOD) success, compared with 84.6\% and 43.3\% for Original GaP (Table~\ref{tab:e2_policy}). Appendix~\ref{sec:appendix_agent_protocol} describes policy selection.

\begin{table*}[t]
\centering\small
\setlength{\tabcolsep}{5pt}\renewcommand{\arraystretch}{1.18}
\caption{\textbf{Simulation-scale policy learning and generalization.} Success (\%) over 13 conditions per task/split. Task columns report ID; OOD averages layout and dynamics shifts with equal task weights. Bold: column best, including ties. Red superscripts: percentage-point gains before rounding, comparing R0 with calibrated GaP and R1 with R0.}
\label{tab:e2_policy}
\begin{tabularx}{\textwidth}{>{\raggedright\arraybackslash}X c c c c c c}
\toprule
\textbf{Method} & \textbf{Rope S} & \textbf{Routing} & \shortstack{\textbf{Cloth}\\\textbf{(single fold)}} & \textbf{Plush} & \textbf{ID Avg} & \textbf{OOD Avg} \\
\midrule
Original GaP~\cite{chen2026gap} + Default Asset & \textbf{100.0} & 61.5 & 76.9 & 84.6 & 80.8 & 47.1 \\
Original GaP + Calibrated Asset & \textbf{100.0} & \textbf{69.2} & 84.6 & 84.6 & 84.6 & 43.3 \\
ACT~\cite{zhao2023act} & 0.0 & 0.0 & 0.0 & 38.5 & 9.6 & 5.8 \\
Physics MPPI~\cite{williams2017mppi} + Frozen Asset & 84.6 & 0.0 & 46.2 & 0.0 & 32.7 & 28.8 \\
\midrule
\rowcolor{black!4}
\textbf{Ours (R0)} & \textbf{100.0} & \textbf{69.2} & 84.6 & \textbf{100.0} & 88.5\textsuperscript{\textcolor{red!80!black}{$\uparrow3.8$}} & 51.9\textsuperscript{\textcolor{red!80!black}{$\uparrow8.7$}} \\
\rowcolor{blue!5}
\textbf{Ours (R1)} & \textbf{100.0} & 61.5 & \textbf{100.0}\textsuperscript{\textcolor{red!80!black}{$\uparrow15.4$}} & \textbf{100.0} & \textbf{90.4}\textsuperscript{\textcolor{red!80!black}{$\uparrow1.9$}} & \textbf{56.7}\textsuperscript{\textcolor{red!80!black}{$\uparrow4.8$}} \\
\bottomrule
\end{tabularx}
\par\smallskip
{\footnotesize R0/R1: initial/feedback-adapted policies.}
\end{table*}

\noindent\textbf{Learning through Active Physical Experimentation.}
In a separate Routing study, four ASL variants started from the same graph. We varied access to dynamics feedback and tools for inspecting trajectories and testing alternative actions. For each variant, we froze the graph that solved the most layouts out of eight, breaking ties in favor of later revisions, and tested it on 16 new layouts.

\begin{table}[tb]
\centering\small
\caption{\textbf{Effect of Active Physical Experimentation on Policy Learning.} Each row shows one revision history on eight development layouts. A dash marks early stopping after two consecutive $8/8$ scores.}
\label{tab:routing_iteration}
\definecolor{routingFirst}{HTML}{EAF2FA}
\definecolor{routingAccent}{HTML}{204F7A}
\newcommand{\routingOn}{\ding{51}}
\newcommand{\routingOff}{\textcolor{black!46}{\ding{55}}}
\newcolumntype{Q}[1]{>{\centering\arraybackslash}m{#1\linewidth}}
\setlength{\tabcolsep}{0pt}
\renewcommand{\arraystretch}{1.35}
\begin{tabular}{Q{.205}Q{.165}Q{.09}>{\columncolor{routingFirst}}Q{.09}*{3}{Q{.09}}Q{.18}}
\toprule
\multicolumn{2}{c}{\textbf{Added to ASL}} &
\multicolumn{5}{c}{\textbf{Successes on 8 development layouts}} &
\textbf{Held out} \\
\cmidrule(lr){1-2}\cmidrule(lr){3-7}\cmidrule(lr){8-8}
Dynamics feedback & Physical tools & Initial & \textcolor{routingAccent}{\textbf{Rev.~1}} & Rev.~2 & Rev.~3 & Rev.~4 & 16 layouts \\
\midrule
\routingOff & \routingOff & 2 & 0 & 1 & 0 & 5 & 2/16 \\
\routingOn  & \routingOff & 2 & 0 & 3 & 4 & 8 & 15/16 \\
\routingOff & \routingOn  & 2 & 8 & 7 & 8 & 8 & 15/16 \\
\routingOn  & \routingOn  & 2 & 7 & 8 & 8 & --- & \textbf{16/16} \\
\bottomrule
\end{tabular}
\end{table}

Both variants with tools reached $8/8$ within two revisions. The feedback-only variant took four (Table~\ref{tab:routing_iteration}). On new layouts, the full agent solved $16/16$, compared with $15/16$ for either addition alone and $2/16$ for neither. Table~\ref{tab:matched_feedback} tests dynamics feedback on matched starts.

The agent simulated skipping a repositioning move. The rope still crossed both pillars correctly, but the gripper could no longer reach it. The agent kept the move.

\subsection{Model--Policy Co-evolution through Real-World Feedback}
\label{sec:exp_e3}

\noindent\textbf{Real-World Manipulation Performance.}
After one round of real-world feedback, AOE completed $44/52$ robot trials (R1), up from $36/52$ (R0), a gain of 15.4 percentage points (Fig.~\ref{fig:real_world_results}). We ran 13 independent trials per task and method with frozen policies and fixed reference materials. R1 gained four completions on Cloth, three on Routing and two on Rope S, and lost one on Plush. GaP achieved 53.8\% success with default assets and 67.3\% with calibrated assets.

\begin{figure*}[!t]
\centering
\includegraphics[width=\textwidth]{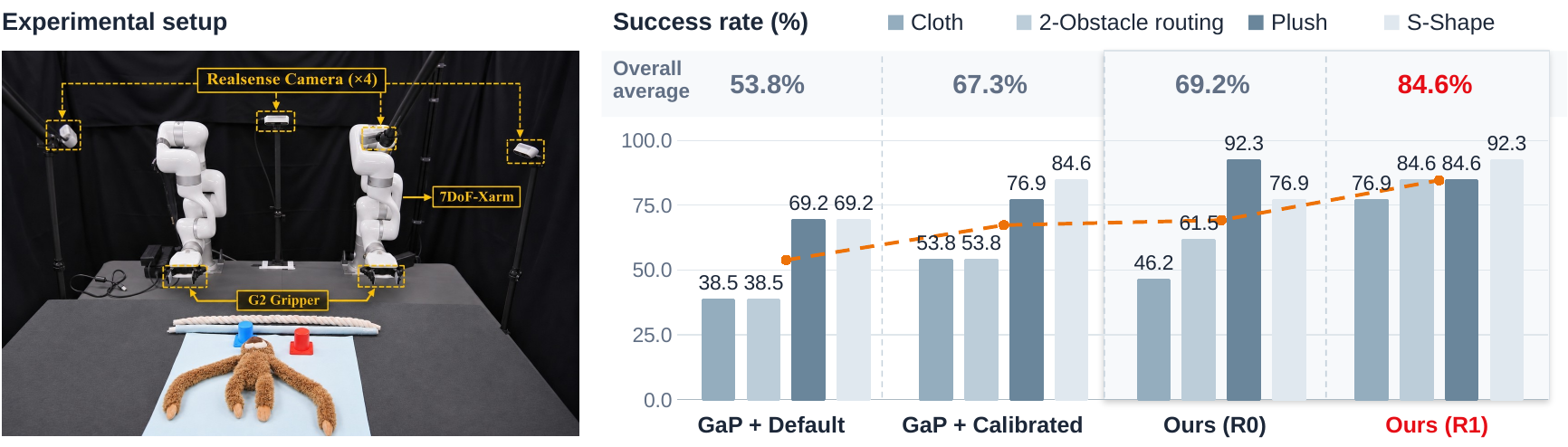}
\caption{\textbf{Real-world manipulation.} Left: experimental setup. Right: task success rates over 13 hardware trials per method and task. The percentages above the bars give each method's mean across the four tasks. Policies are frozen during evaluation.}
\label{fig:real_world_results}
\end{figure*}

\noindent\textbf{Selecting Physical Models for Rehearsal.}
We replayed measured robot motions to compare predicted and observed changes in task features (Eq.~\ref{eq:action_response}). On recorded development windows, the updated rod reduced response MAE from 10.24 to 6.44\,mm on Routing and from 5.69 to 5.06\,mm on Rope S. We used it to rehearse candidate actions for both tasks.

For Cloth, the candidate model predicted the response to one fold more accurately, yet its surface MAE over the full validation recording increased (Appendix~\ref{sec:appendix_e3}). We kept the reference sheet and revised the policy's placement and release bounds. On hardware, Cloth completions rose from $6/13$ to $10/13$.

\noindent\textbf{Revisiting a Blocked Grasp.}
After the first Routing wrap, collision checking rejected a tail grasp near the second pillar (Fig.~\ref{fig:feedback_repair}). The agent proposed grasping the middle of the rope to move the tail within reach while preserving the first wrap. We compared both actions in simulation on three obstructed starts derived from one recording. Middle regrasp restored access on all three, compared with none for direct grasping. One continuation completed the route, while the other two exceeded the gap limit at final placement.

The agent removed a redundant drag and rehearsed two programs on three training starts each. On separate starts from the same scene, the selected graph completed two full routes without invoking the branch and one post-wrap continuation that used it (Appendix~\ref{sec:routing_graph_revision}).

\noindent\textbf{Model and Policy Updates in Routing.}
In a separate simulation study, we paired each policy with each rod model on three matched development starts (Table~\ref{tab:routing_model_policy}). The initial policy completed no routes with either model. The revised policy completed $1/3$ with the reference rod and $2/3$ with the updated rod. On the start where the outcome changed, the tip met the tolerance in both simulations. Only the updated rod cleared the first pillar (Fig.~\ref{fig:routing_paired_terminal}).

\begin{figure*}[!t]
\centering
\includegraphics[width=\textwidth]{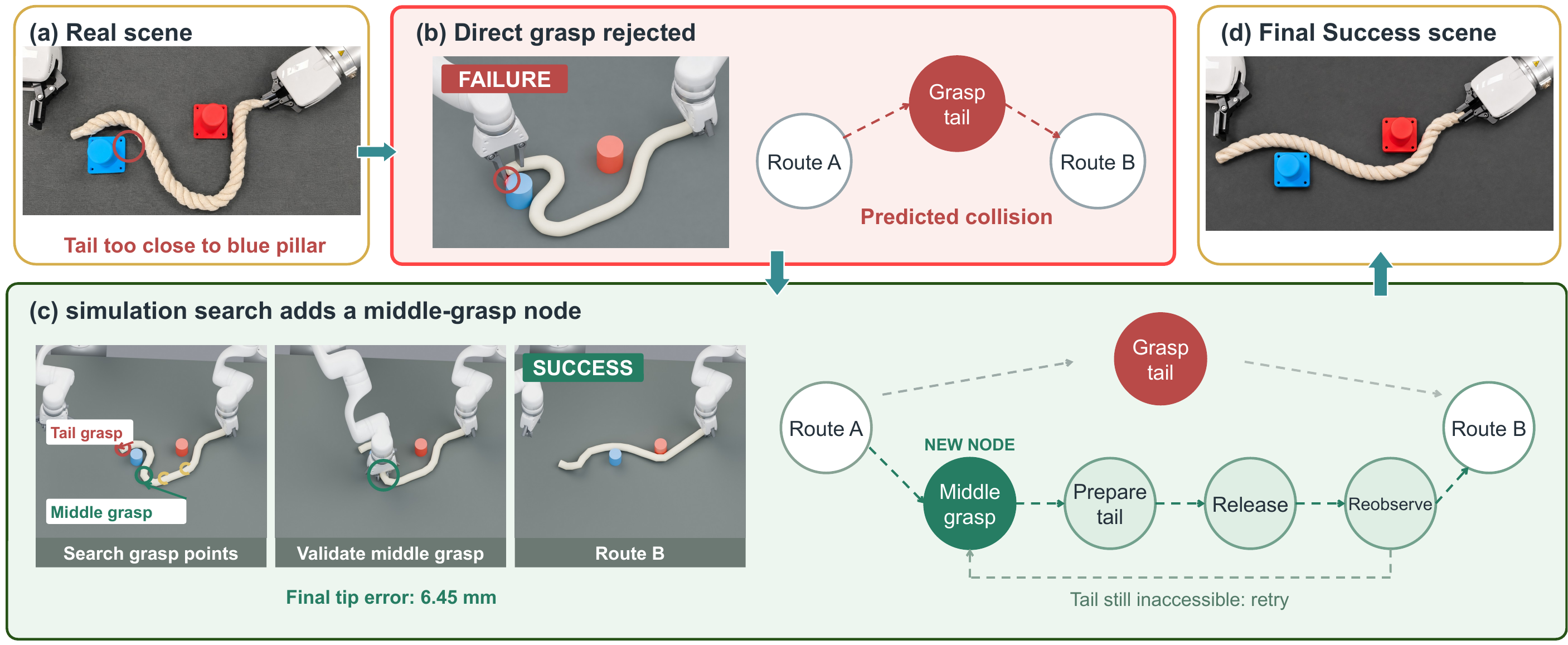}
\caption{\textbf{Real-feedback-driven skill repair.} (a) After the first wrap, the tail lies too close to the blue pillar. (b) Collision checking rejects the direct tail grasp. (c) The revised graph uses the agent-proposed middle regrasp to reposition the tail, then releases and checks access before proceeding. The simulated training continuation ends with a 6.45\,mm tip error. (d) Final configuration on the real robot after it used the middle regrasp to complete the route.}
\label{fig:feedback_repair}
\end{figure*}

\endgroup

\section{Conclusion}
\label{sec:discussion}
Act, Observe, Evolve (AOE) uses real interactions to build reusable physical models of deformable objects. An agent can then test alternative actions from the same simulated state and trace how each choice affects subsequent skills. During deployment, measured object motion guides model refinement, while difficult decisions identify states to revisit in simulation. After one round of real-world feedback, AOE completed 44 of 52 robot trials across four tasks, up from 36 of 52 before revision.

\noindent\textbf{Limitations and future work.}
Our framework relies on visible surface motion and calibrated interactions, limiting state estimation under severe occlusion and prediction under unfamiliar contacts. Agentic policy refinement depends on task-specific dynamics feedback and the fidelity of simulated physical responses. Future work will investigate how successive rounds of real-world interaction affect model accuracy and policy performance over longer deployments. We will also study how to select informative interactions under uncertainty and reuse simulation experience across objects and tasks.

\label{page:main_end}

\bibliographystyle{abbrvnat}
\bibliography{aoe-arxiv/references}

@article{zhang2026worldstring,
  title={{WorldString}: Differentiable Neural Objects from Geometry to Action},
  author={Zhang, Shaoqiu and Xu, Kunqi and Nie, Jingchen and Tang, Tianshu and Wu, Jiaxin and Li, Sirui and Jiang, Guangqi and Liu, Isabella and Ye, Jianglong and Liu, Sifei and Liu, Ziwei and Zou, Xueyan},
  journal={arXiv preprint arXiv:2605.18743v3},
  year={2026},
  url={https://arxiv.org/abs/2605.18743v3}
}

@article{jing2026tempovla,
  title={{TempoVLA}: Learning Speed-Controllable Vision-Language-Action Policies},
  author={Jing, Dong and Nie, Jingchen and Zhang, Tianqi and Liu, Jiaqi and Yao, Huaxiu and Lu, Zhiwu and Ding, Mingyu},
  journal={arXiv preprint arXiv:2606.06491},
  year={2026},
  url={https://arxiv.org/abs/2606.06491}
}

@inproceedings{jiang2025phystwin,
  title={PhysTwin: Physics-Informed Reconstruction and Simulation of Deformable Objects from Videos},
  author={Jiang, Hanxiao and Hsu, Hao-Yu and Zhang, Kaifeng and Yu, Hsin-Ni and Wang, Shenlong and Li, Yunzhu},
  booktitle={Proceedings of the IEEE/CVF International Conference on Computer Vision},
  pages={7219--7230},
  year={2025},
  url={https://openaccess.thecvf.com/content/ICCV2025/html/Jiang_PhysTwin_Physics-Informed_Reconstruction_and_Simulation_of_Deformable_Objects_from_Videos_ICCV_2025_paper.html}
}

@misc{newtonphysics,
  author={{The Newton Contributors}},
  title={{Newton}: {GPU}-accelerated physics simulation for robotics and simulation research},
  year={2025},
  howpublished={\url{https://github.com/newton-physics/newton}},
  note={Software and documentation}
}

@article{zhang2025pgnd,
  title={Particle-Grid Neural Dynamics for Learning Deformable Object Models from {RGB-D} Videos},
  author={Zhang, Kaifeng and Li, Baoyu and Hauser, Kris and Li, Yunzhu},
  journal={arXiv preprint arXiv:2506.15680},
  year={2025},
  url={https://arxiv.org/abs/2506.15680}
}

@article{patel2026pgrd,
  title={Learning Physics-Guided Residual Dynamics for Deformable Object Simulation},
  author={Patel, Shivansh and Zhang, Kaifeng and Pokkali, Sanjay and Lazebnik, Svetlana and Li, Yunzhu},
  journal={arXiv preprint arXiv:2607.13451},
  year={2026},
  url={https://arxiv.org/abs/2607.13451}
}

@article{chen2026empm,
  title={{EMPM}: Embodied {MPM} for Modeling and Simulation of Deformable Objects},
  author={Chen, Yunuo and Hu, Yafei and Sun, Lingfeng and Kusnur, Tushar and Herlant, Laura and Jiang, Chenfanfu},
  journal={IEEE Robotics and Automation Letters},
  year={2026},
  url={https://embodied-mpm.github.io/}
}

@article{huang2026soma,
  title={{SoMA}: A Real-to-Sim Neural Simulator for Robotic Soft-body Manipulation},
  author={Huang, Mu and Wang, Hui and Ren, Kerui and Xu, Linning and Zhou, Yunsong and Yu, Mulin and Dai, Bo and Pang, Jiangmiao},
  journal={arXiv preprint arXiv:2602.02402},
  year={2026},
  url={https://arxiv.org/abs/2602.02402}
}

@article{zhang2025real,
  title={Real-to-Sim Robot Policy Evaluation with Gaussian Splatting Simulation of Soft-Body Interactions},
  author={Zhang, Kaifeng and Sha, Shuo and Jiang, Hanxiao and Loper, Matthew and Song, Hyunjong and Cai, Guangyan and Xu, Zhuo and Hu, Xiaochen and Zheng, Changxi and Li, Yunzhu},
  journal={arXiv preprint arXiv:2511.04665},
  year={2025},
  url={https://real2sim-eval.github.io/}
}

@article{chen2026robosimstudio,
  title={{RoboSimStudio}: An Interactive Toolkit for Human and Agent Rapid {Real2Sim} of Robot Manipulation Tasks},
  author={Chen, Kaiyuan and Xie, Shuangyu and Yoo, Uksang and Zhu, Xinyue and Magner, Cael and Zhu, Alvin and Kim, Daehwa and Heiden, Eric and Coumans, Erwin and Macklin, Miles and Huang, Spencer and Goldberg, Ken},
  journal={arXiv preprint arXiv:2610.18835},
  year={2026},
  url={https://arxiv.org/abs/2610.18835}
}

@article{chen2026asl,
  title={A Controlled Study of Models, Skills, Feedback, and Curriculum in Agentic Robotics},
  author={Chen, Kaiyuan and Zhu, Xinyue and Xie, Shuangyu and Yoo, Uksang and Luong, Thi Thu Phuong and Gualtieri, Marcus and Juette, Christian and Ren, Liu and Huang, Spencer and Goldberg, Ken},
  journal={arXiv preprint arXiv:2611.09030},
  year={2026},
  url={https://arxiv.org/abs/2611.09030}
}

@inproceedings{chen2026gap,
  title={{GaP}: A Graph-as-Policy Multi-Agent Self-Learning Harness for Variational Automation Tasks},
  author={Chen, Kaiyuan and Xie, Shuangyu and Fu, Letian and Yu, Justin and Pacini, William and Bajamahal, Sandeep and Kim, Hudson and Drake, Jaimyn and Kim, Daehwa and Xue, Haoru and Francis, Jonathan and Juette, Christian and Schaldenbrand, Peter and Seker, Muhammet Yunus and Wickramarachchi, Ruwan and Yoo, Uksang and Wang, Guanzhi and Murali, Adithyavairavan and Sundaralingam, Balakumar and Sastry, S. Shankar and Huang, Spencer and Zhu, Yuke and Fan, Linxi and Goldberg, Ken},
  booktitle={Conference on Robot Learning},
  year={2026},
  url={https://arxiv.org/abs/2607.05369}
}

@article{singh2026defflow,
  title={{DefFlow}: Goal-Conditioned Deformable Object Manipulation using {3D} Point Flows},
  author={Singh, Gaurav and Orozco, Sergio and Duong, Ryan and Akbulut, Mete Tuluhan and Konidaris, George and Sridhar, Srinath},
  journal={arXiv preprint arXiv:2610.22827},
  year={2026},
  url={https://arxiv.org/abs/2610.22827}
}

@article{cao2026dlolab,
  title={{DLO-Lab}: Benchmarking Deformable Linear Object Manipulations with Differentiable Physics},
  author={Cao, Junyi and Wang, Yian and Xiong, Ziyan and Lin, Chunru and Chen, Zhehuan and Gan, Chuang},
  journal={arXiv preprint arXiv:2606.04206},
  year={2026},
  url={https://arxiv.org/abs/2606.04206}
}

@inproceedings{wang2026phys2real,
  title={{Phys2Real}: Fusing {VLM} Priors with Interactive Online Adaptation for Uncertainty-Aware Sim-to-Real Manipulation},
  author={Wang, Maggie and Tian, Stephen and Swann, Aiden and Shorinwa, Ola and Wu, Jiajun and Schwager, Mac},
  booktitle={IEEE International Conference on Robotics and Automation},
  year={2026},
  url={https://phys2real.github.io/}
}

@article{liang2022codeaspolicies,
  title={Code as Policies: Language Model Programs for Embodied Control},
  author={Liang, Jacky and Huang, Wenlong and Xia, Fei and Xu, Peng and Hausman, Karol and Ichter, Brian and Florence, Pete and Zeng, Andy},
  journal={arXiv preprint arXiv:2209.07753},
  year={2022},
  url={https://arxiv.org/abs/2209.07753}
}

@inproceedings{huang2023voxposer,
  title={{VoxPoser}: Composable {3D} Value Maps for Robotic Manipulation with Language Models},
  author={Huang, Wenlong and Wang, Chen and Zhang, Ruohan and Li, Yunzhu and Wu, Jiajun and Li, Fei-Fei},
  booktitle={Proceedings of the 7th Conference on Robot Learning},
  volume={229},
  pages={540--562},
  year={2023},
  url={https://proceedings.mlr.press/v229/huang23b.html}
}

@inproceedings{jiang2025gsworld,
  title={{GSWorld}: Closed-Loop Photo-Realistic Simulation Suite for Robotic Manipulation},
  author={Jiang, Guangqi and Chang, Haoran and Qiu, Ri-Zhao and Liang, Yutong and Ji, Mazeyu and Zhu, Jiyue and Dong, Zhao and Zou, Xueyan and Wang, Xiaolong},
  booktitle={IEEE International Conference on Robotics and Automation (ICRA)},
  year={2026},
  url={https://3dgsworld.github.io/}
}

@inproceedings{xiao2026enpire,
  title={{ENPIRE}: Agentic Robot Policy Self-Improvement in the Real World},
  author={Xiao, Wenli and Xie, Jia and Zhang, Tonghe and Lin, Haotian and Fu, Letian and Xue, Haoru and Lu, Jalen and Yang, Yi and Dai, Cunxi and Wang, Zi and Wu, Jimmy and Wang, Guanzhi and Sastry, S. Shankar and Goldberg, Ken and Fan, Linxi and Zhu, Yuke and Shi, Guanya},
  booktitle={Conference on Robot Learning},
  year={2026},
  url={https://arxiv.org/abs/2606.19980}
}

@article{team2026acecap,
  title={{ACE-CaP-0}: Real-World Code-as-Policies in the Era of Experience},
  author={{ACE-CaP Team} and Wei, Changxu and Qing, Yunpeng and Ma, Guozheng and Liu, Bowen and He, Zexin and Kong, Yilun and Gu, Haoming and Liu, Jingyuan and Zhu, Tianyu and Wang, Jianfei and Kou, Junqiang and Mo, Huinan and Lv, Hao and Li, Pengbin and Wang, Yuesong and Li, Bo and Zhou, Huan and Liu, Shunyu and Liu, Chunxiao and Jin, Bixuan and Yin, Shaopeng and Wang, Fei and Hou, Zhi and Huang, Jiaxing and Zou, Changqing and Tao, Dacheng and Wang, Xiaogang},
  journal={arXiv preprint arXiv:2611.16872},
  year={2026},
  url={https://arxiv.org/abs/2611.16872}
}

@article{hu2026simex,
  title={{SimEX}: Simulation-Integrated Robotics AutoResearch},
  author={Hu, Jiaheng and Martin-Martin, Roberto and Stone, Peter and Duan, Rocky and Jiang, Zhenyu and Shi, Guanya},
  journal={arXiv preprint arXiv:2609.38982},
  year={2026},
  url={https://arxiv.org/abs/2609.38982}
}

@inproceedings{lin2021softgym,
  title={{SoftGym}: Benchmarking Deep Reinforcement Learning for Deformable Object Manipulation},
  author={Lin, Xingyu and Wang, Yufei and Olkin, Jake and Held, David},
  booktitle={Proceedings of the 2020 Conference on Robot Learning},
  volume={155},
  pages={432--448},
  year={2021},
  url={https://proceedings.mlr.press/v155/lin21a.html}
}

@inproceedings{chen2023daxbench,
  title={{DaXBench}: Benchmarking Deformable Object Manipulation with Differentiable Physics},
  author={Chen, Siwei and Xu, Yiqing and Yu, Cunjun and Li, Linfeng and Ma, Xiao and Xu, Zhongwen and Hsu, David},
  booktitle={International Conference on Learning Representations},
  year={2023},
  url={https://arxiv.org/abs/2210.13066}
}

@inproceedings{torne2024rialto,
  title={Reconciling Reality through Simulation: A Real-to-Sim-to-Real Approach for Robust Manipulation},
  author={Torne, Marcel and Simeonov, Anthony and Li, Zechu and Chan, April and Chen, Tao and Gupta, Abhishek and Agrawal, Pulkit},
  booktitle={Robotics: Science and Systems},
  year={2024},
  url={https://www.roboticsproceedings.org/rss20/p015.pdf}
}

@article{kamaras2025distributional,
  title={A Distributional Treatment of {Real2Sim2Real} for Object-Centric Agent Adaptation in Vision-Driven Deformable Linear Object Manipulation},
  author={Kamaras, Georgios and Ramamoorthy, Subramanian},
  journal={IEEE Robotics and Automation Letters},
  volume={10},
  number={8},
  pages={8075--8082},
  year={2025},
  doi={10.1109/LRA.2025.3581744},
  url={https://arxiv.org/abs/2502.18615}
}

@inproceedings{zhang2026agenticr2s2r,
  title={Agentic Visuomotor Policy Learning via Real-to-Sim-to-Real},
  author={Zhang, Kaifeng and Wu, Chao-Yuan and Li, Yunzhu},
  booktitle={Conference on Robot Learning, Late-Breaking Results},
  note={Extended abstract},
  year={2026},
  url={https://agentic-real2sim2real.github.io/assets/paper.pdf}
}

@article{kim2026egophys,
  author = {Kim, Hyunjin and Qiu, Ri-Zhao and Das, Rocktim Jyoti and Jiang, Guangqi and Manocha, Dinesh and Wang, Xiaolong},
  title = {{EgoPhys}: Physics-Informed Digital Twins for Deformable Objects from Egocentric Video},
  journal = {arXiv preprint arXiv:2606.16202},
  year = {2026},
  url = {https://arxiv.org/abs/2606.16202}
}

@article{chen2026diaggen,
  title={{DiagGen}: Agentic Generation of Deformable Assets with Sim-based Diagnostics for Robotic Simulation},
  author={Chen, Guanxiong and Qu, Yiduo and Xia, Qianjun and Jing, Pengyu and Cheng, Yixian and Ma, Bole and Yang, Pengzhi and Zhou, Bingyang and Li, Ziming and Suri, Shashwat and Sun, Gongbo and Liu, Chao and Chen, Peter Yichen and Zeng, Ziqiu and Shi, Fan},
  journal={arXiv preprint arXiv:2609.23103},
  year={2026},
  url={https://arxiv.org/abs/2609.23103}
}

@inproceedings{hu2020difftaichi,
  title={{DiffTaichi}: Differentiable Programming for Physical Simulation},
  author={Hu, Yuanming and Anderson, Luke and Li, Tzu-Mao and Sun, Qi and Carr, Nathan and Ragan-Kelley, Jonathan and Durand, Fr{\'e}do},
  booktitle={International Conference on Learning Representations},
  year={2020},
  url={https://arxiv.org/abs/1910.00935}
}

@inproceedings{sundaresan2022diffcloud,
  title={{DiffCloud}: Real-to-Sim from Point Clouds with Differentiable Simulation and Rendering of Deformable Objects},
  author={Sundaresan, Priya and Antonova, Rika and Bohg, Jeannette},
  booktitle={IEEE/RSJ International Conference on Intelligent Robots and Systems},
  year={2022},
  url={https://arxiv.org/abs/2204.03139}
}

@article{li2022diffcloth,
  title={{DiffCloth}: Differentiable Cloth Simulation with Dry Frictional Contact},
  author={Li, Yifei and Du, Tao and Wu, Kui and Xu, Jie and Matusik, Wojciech},
  journal={ACM Transactions on Graphics},
  volume={42},
  number={1},
  year={2022},
  doi={10.1145/3527660},
  url={https://doi.org/10.1145/3527660}
}

@inproceedings{huang2021plasticinelab,
  title={{PlasticineLab}: A Soft-Body Manipulation Benchmark with Differentiable Physics},
  author={Huang, Zhiao and Hu, Yuanming and Du, Tao and Zhou, Siyuan and Su, Hao and Tenenbaum, Joshua B. and Gan, Chuang},
  booktitle={International Conference on Learning Representations},
  year={2021},
  url={https://arxiv.org/abs/2104.03311}
}

@inproceedings{mandlekar2023mimicgen,
  title={{MimicGen}: A Data Generation System for Scalable Robot Learning using Human Demonstrations},
  author={Mandlekar, Ajay and Nasiriany, Soroush and Wen, Bowen and Akinola, Iretiayo and Narang, Yashraj and Fan, Linxi and Zhu, Yuke and Fox, Dieter},
  booktitle={Proceedings of the 7th Conference on Robot Learning},
  volume={229},
  pages={1820--1864},
  year={2023},
  url={https://proceedings.mlr.press/v229/mandlekar23a.html}
}

@inproceedings{wang2024robogen,
  title={{RoboGen}: Towards Unleashing Infinite Data for Automated Robot Learning via Generative Simulation},
  author={Wang, Yufei and Xian, Zhou and Chen, Feng and Wang, Tsun-Hsuan and Wang, Yian and Fragkiadaki, Katerina and Erickson, Zackory and Held, David and Gan, Chuang},
  booktitle={Proceedings of the 41st International Conference on Machine Learning},
  volume={235},
  pages={51936--51983},
  year={2024},
  url={https://proceedings.mlr.press/v235/wang24cc.html}
}

@inproceedings{ichter2023saycan,
  title={Do As I Can, Not As I Say: Grounding Language in Robotic Affordances},
  author={Ichter, Brian and Brohan, Anthony and Chebotar, Yevgen and Finn, Chelsea and Hausman, Karol and Herzog, Alexander and Ho, Daniel and Ibarz, Julian and Irpan, Alex and Jang, Eric and Julian, Ryan and Kalashnikov, Dmitry and Levine, Sergey and Lu, Yao and Parada, Carolina and Rao, Kanishka and Sermanet, Pierre and Toshev, Alexander T. and Vanhoucke, Vincent and Xia, Fei and Xiao, Ted and Xu, Peng and Yan, Mengyuan and Brown, Noah and Ahn, Michael and Cortes, Omar and Sievers, Nicolas and Tan, Clayton and Xu, Sichun and Reyes, Diego and Rettinghouse, Jarek and Quiambao, Jornell and Pastor, Peter and Luu, Linda and Lee, Kuang-Huei and Kuang, Yuheng and Jesmonth, Sally and Joshi, Nikhil J. and Jeffrey, Kyle and Ruano, Rosario Jauregui and Hsu, Jasmine and Gopalakrishnan, Keerthana and David, Byron and Zeng, Andy and Fu, Chuyuan Kelly},
  booktitle={Proceedings of the 6th Conference on Robot Learning},
  volume={205},
  pages={287--318},
  year={2023},
  url={https://proceedings.mlr.press/v205/ichter23a.html}
}

@article{huang2022innermonologue,
  title={Inner Monologue: Embodied Reasoning through Planning with Language Models},
  author={Huang, Wenlong and Xia, Fei and Xiao, Ted and Chan, Harris and Liang, Jacky and Florence, Pete and Zeng, Andy and Tompson, Jonathan and Mordatch, Igor and Chebotar, Yevgen and Sermanet, Pierre and Brown, Noah and Jackson, Tomas and Luu, Linda and Levine, Sergey and Hausman, Karol and Ichter, Brian},
  journal={arXiv preprint arXiv:2207.05608},
  year={2022},
  url={https://arxiv.org/abs/2207.05608}
}

@misc{gpt6astra,
  author       = {{OpenAI}},
  title        = {{GPT-6 Astra}: A New Generation of Intelligence},
  howpublished = {OpenAI announcement},
  year         = {2026},
  url          = {https://openai.com/index/gpt-6-astra/}
}

@book{system12,
  author    = {Kahneman, Daniel},
  title     = {Thinking, Fast and Slow},
  publisher = {Farrar, Straus and Giroux},
  year      = {2011}
}

@misc{astra_policy_eval,
  author        = {Zhang, Wenbo and Wang, Kaixuan and Ouyang, Yutao
                   and Huang, Xiaoyu and Li, Liyang and Su, Kailun
                   and Jin, Weiyang and Chai, Wenhao and Liang, Haotian
                   and Dou, Zhiyang and Chen, Yue and Chen, Tianxing},
  title         = {An Unexpected Robot Policy: Early Evaluations of {GPT-6 Astra} on {RoboDojo} and Beyond},
  year          = {2026},
  eprint        = {2609.24170},
  archivePrefix = {arXiv}
}

@article{realworld_rl,
  author  = {Ibarz, Julian and Tan, Jie and Finn, Chelsea
             and Kalakrishnan, Mrinal and Pastor, Peter
             and Levine, Sergey},
  title   = {How to Train Your Robot with Deep Reinforcement Learning: Lessons We Have Learned},
  journal = {The International Journal of Robotics Research},
  volume  = {40},
  number  = {4--5},
  year    = {2021}
}

@article{zheng2024diffcp,
  title={Differentiable Cloth Parameter Identification and State Estimation in Manipulation},
  author={Zheng, Dongzhe and Yao, Siqiong and Xu, Wenqiang and Lu, Cewu},
  journal={IEEE Robotics and Automation Letters},
  year={2024},
  volume={9},
  number={3},
  pages={2519--2526},
  doi={10.1109/lra.2024.3357039},
  url={https://arxiv.org/abs/2311.05141}
}

@inproceedings{jakobsson2026wiggle,
  title={Wiggle and Go! System Identification for Zero-Shot Dynamic Rope Manipulation},
  author={Jakobsson, Arthur and Mahajan, Abhinav and Pullalarevu, Karthik and Suresh, Krishna and Yao, Yunchao and Mao, Yuemin and Duisterhof, Bardienus and Syed, Shahram Najam and Ichnowski, Jeffrey},
  booktitle={Conference on Robot Learning},
  year={2026},
  url={https://wiggleandgo.github.io/}
}

@inproceedings{liang2020activeexploration,
  title={Learning Active Task-Oriented Exploration Policies for Bridging the Sim-to-Real Gap},
  author={Liang, Jacky and Saxena, Saumya and Kroemer, Oliver},
  booktitle={Robotics: Science and Systems},
  year={2020},
  url={https://roboticsproceedings.org/rss16/p085.html}
}

@article{chen2026agenticreal2sim,
  title={Agentic {Real2Sim}: Physics-based World Modeling with Vision-Language Agents},
  author={Chen, Guanxiong and Xia, Qianjun and Peng, Jiawei and Zhang, Heng and Jing, Pengyu and Ma, Bole and Qian, Justin and Cheng, Yixian and Jiao, Ziyi and Zhou, Bingyang and Qu, Yiduo and Ye, Luoxin and Zhang, Kaifeng and Wang, Kunyi and Zeng, Weijia and Chen, Yunuo and Yang, Pengzhi and Zeng, Ziqiu and Luo, Siyuan and Wang, Huamin and Liu, Chao and Yuille, Alan and Shi, Fan and Zheng, Changxi and Li, Yunzhu and Jiang, Chenfanfu and Chen, Peter Yichen},
  journal={arXiv preprint arXiv:2607.19190},
  year={2026},
  url={https://arxiv.org/abs/2607.19190}
}

@inproceedings{wang2024gensim,
  title={{GenSim}: Generating Robotic Simulation Tasks via Large Language Models},
  author={Wang, Lirui and Ling, Yiyang and Yuan, Zhecheng and Shridhar, Mohit and Bao, Chen and Qin, Yuzhe and Wang, Bailin and Xu, Huazhe and Wang, Xiaolong},
  booktitle={International Conference on Learning Representations},
  year={2024},
  url={https://proceedings.iclr.cc/paper_files/paper/2024/hash/143ea4a156ef64f32d4d905206cf32e1-Abstract-Conference.html}
}

@inproceedings{ma2024eureka,
  title={{Eureka}: Human-Level Reward Design via Coding Large Language Models},
  author={Ma, Yecheng Jason and Liang, William and Wang, Guanzhi and Huang, De-An and Bastani, Osbert and Jayaraman, Dinesh and Zhu, Yuke and Fan, Linxi and Anandkumar, Anima},
  booktitle={International Conference on Learning Representations},
  year={2024},
  url={https://proceedings.iclr.cc/paper_files/paper/2024/hash/70c26937fbf3d4600b69a129031b66ec-Abstract-Conference.html}
}

@inproceedings{liu2023reflect,
  title={{REFLECT}: Summarizing Robot Experiences for Failure Explanation and Correction},
  author={Liu, Zeyi and Bahety, Arpit and Song, Shuran},
  booktitle={Proceedings of the 7th Conference on Robot Learning},
  year={2023},
  volume={229},
  pages={3468--3484},
  url={https://proceedings.mlr.press/v229/liu23g.html}
}

@inproceedings{peng2018dynamicsrandomization,
  title={Sim-to-Real Transfer of Robotic Control with Dynamics Randomization},
  author={Peng, Xue Bin and Andrychowicz, Marcin and Zaremba, Wojciech and Abbeel, Pieter},
  booktitle={IEEE International Conference on Robotics and Automation},
  year={2018},
  pages={3803--3810},
  doi={10.1109/icra.2018.8460528},
  url={https://ieeexplore.ieee.org/document/8460528}
}

@inproceedings{chebotar2019simopt,
  title={Closing the Sim-to-Real Loop: Adapting Simulation Randomization with Real World Experience},
  author={Chebotar, Yevgen and Handa, Ankur and Makoviychuk, Viktor and Macklin, Miles and Issac, Jan and Ratliff, Nathan and Fox, Dieter},
  booktitle={IEEE International Conference on Robotics and Automation},
  year={2019},
  pages={8973--8979},
  doi={10.1109/icra.2019.8793789},
  url={https://ieeexplore.ieee.org/document/8793789}
}

@inproceedings{ramos2019bayessim,
  title={{BayesSim}: adaptive domain randomization via probabilistic inference for robotics simulators},
  author={Ramos, Fabio and Possas, Rafael and Fox, Dieter},
  booktitle={Robotics: Science and Systems},
  year={2019},
  url={https://roboticsproceedings.org/rss15/p29.html}
}

@inproceedings{ren2023adaptsim,
  title={{AdaptSim}: Task-Driven Simulation Adaptation for Sim-to-Real Transfer},
  author={Ren, Allen Z. and Dai, Hongkai and Burchfiel, Benjamin and Majumdar, Anirudha},
  booktitle={Proceedings of the 7th Conference on Robot Learning},
  year={2023},
  volume={229},
  pages={3434--3452},
  url={https://proceedings.mlr.press/v229/ren23b.html}
}

@inproceedings{tobin2017domainrandomization,
  title={Domain Randomization for Transferring Deep Neural Networks from Simulation to the Real World},
  author={Tobin, Josh and Fong, Rachel and Ray, Alex and Schneider, Jonas and Zaremba, Wojciech and Abbeel, Pieter},
  booktitle={IEEE/RSJ International Conference on Intelligent Robots and Systems},
  year={2017},
  doi={10.1109/IROS.2017.8202133},
  url={https://doi.org/10.1109/IROS.2017.8202133}
}

@inproceedings{qin2023dexpoint,
  title={{DexPoint}: Generalizable Point Cloud Reinforcement Learning for Sim-to-Real Dexterous Manipulation},
  author={Qin, Yuzhe and Huang, Binghao and Yin, Zhao-Heng and Su, Hao and Wang, Xiaolong},
  booktitle={Proceedings of the 6th Conference on Robot Learning},
  year={2023},
  volume={205},
  pages={594--605},
  url={https://proceedings.mlr.press/v205/qin23a.html}
}

@inproceedings{lin2022vcd,
  title={Learning Visible Connectivity Dynamics for Cloth Smoothing},
  author={Lin, Xingyu and Wang, Yufei and Huang, Zixuan and Held, David},
  booktitle={Proceedings of the 5th Conference on Robot Learning},
  year={2022},
  volume={164},
  pages={256--266},
  url={https://proceedings.mlr.press/v164/lin22a.html}
}

@inproceedings{vats2025recoverychaining,
  title={{RecoveryChaining}: Learning Local Recovery Policies for Robust Manipulation},
  author={Vats, Shivam and Jha, Devesh K. and Likhachev, Maxim and Kroemer, Oliver and Romeres, Diego},
  booktitle={IEEE/RSJ International Conference on Intelligent Robots and Systems},
  year={2025},
  pages={9776--9783},
  doi={10.1109/iros60139.2025.11245856},
  url={https://ieeexplore.ieee.org/document/11245856}
}

@article{liu2026recova,
  title={{Recova}: Agent-Guided Failure Recovery for Autonomous Robotic Manipulation},
  author={Liu, Isabella and Cheng, An-Chieh and Bjorck, Johan and Yu, Zhiding and Yin, Hongxu and Kautz, Jan and Fan, Linxi and Zhu, Yuke and Liu, Sifei},
  journal={arXiv preprint arXiv:2610.01178},
  year={2026},
  url={https://arxiv.org/abs/2610.01178}
}

@article{streloke2026dloanything,
  title={{DLO-Anything}: Towards a Foundation Model for Deformable Linear Objects},
  author={Streloke, Ludwig and Lang, Matthias and Straub, Christopher and Zeh, Lukas and Weilacher, Alexander and Hartmann, Annalena and Franke, J{\"o}rg},
  journal={arXiv preprint arXiv:2611.40763},
  year={2026},
  url={https://arxiv.org/abs/2611.40763}
}

@inproceedings{li2026deform360,
  title={{Deform360}: A Massive Multi-view Visuotactile Dataset for Deformable World Models},
  author={Li, Hongyu and Fu, Wanjia and Cong, Xiaoyan and Li, Zekun and Huang, Binghao and Jiang, Hanxiao and He, Xintong and Liang, Yiqing and Fu, Rao and Lu, Tao and Sridhar, Srinath and Smith, Kevin A. and Konidaris, George and Li, Yunzhu},
  booktitle={European Conference on Computer Vision},
  year={2026},
  pages={152--172},
  doi={10.1007/978-3-032-37447-9_9},
  url={https://doi.org/10.1007/978-3-032-37447-9_9}
}

@inproceedings{zhao2023act,
  title={Learning Fine-Grained Bimanual Manipulation with Low-Cost Hardware},
  author={Zhao, Tony Z. and Kumar, Vikash and Levine, Sergey and Finn, Chelsea},
  booktitle={Robotics: Science and Systems},
  year={2023},
  doi={10.15607/RSS.2023.XIX.016},
  url={https://www.roboticsproceedings.org/rss19/p016.html}
}

@inproceedings{chi2023diffusionpolicy,
  title={Diffusion Policy: Visuomotor Policy Learning via Action Diffusion},
  author={Chi, Cheng and Feng, Siyuan and Du, Yilun and Xu, Zhenjia and Cousineau, Eric and Burchfiel, Benjamin CM and Song, Shuran},
  booktitle={Robotics: Science and Systems},
  year={2023},
  doi={10.15607/RSS.2023.XIX.026},
  url={https://www.roboticsproceedings.org/rss19/p026.html}
}

@inproceedings{black2025pi0,
  title={{$\pi_0$}: A Vision-Language-Action Flow Model for General Robot Control},
  author={Black, Kevin and Brown, Noah and Driess, Danny and Esmail, Adnan and Equi, Michael Robert and Finn, Chelsea and Fusai, Niccolo and Groom, Lachy and Hausman, Karol and Ichter, Brian and Jakubczak, Szymon and Jones, Tim and Ke, Liyiming and Levine, Sergey and Li-Bell, Adrian and Mothukuri, Mohith and Nair, Suraj and Pertsch, Karl and Shi, Lucy Xiaoyang and Smith, Laura and Tanner, James and Vuong, Quan and Walling, Anna and Wang, Haohuan and Zhilinsky, Ury},
  booktitle={Robotics: Science and Systems},
  year={2025},
  doi={10.15607/RSS.2025.XXI.010},
  url={https://www.roboticsproceedings.org/rss21/p010.html}
}

@article{williams2017mppi,
  title={Model Predictive Path Integral Control: From Theory to Parallel Computation},
  author={Williams, Grady and Aldrich, Andrew and Theodorou, Evangelos A.},
  journal={Journal of Guidance, Control, and Dynamics},
  volume={40},
  number={2},
  pages={344--357},
  year={2017},
  doi={10.2514/1.G001921},
  url={https://doi.org/10.2514/1.G001921}
}

\clearpage
\appendix
\part*{Appendices}
\newcommand{\bodyref}[2]{\ref{#1}}
\renewcommand{\thesection}{S\arabic{section}}
\captionsetup{hypcap=false}
\newenvironment{suppdisplay}[1]
  {\par\addvspace{3pt}\noindent\begin{minipage}{\linewidth}\captionsetup{type=#1,skip=3pt}}
  {\end{minipage}\par\addvspace{3pt}}
\renewenvironment{table}[1][]{\begin{suppdisplay}{table}}{\end{suppdisplay}}
\renewenvironment{table*}[1][]{\begin{suppdisplay}{table}}{\end{suppdisplay}}
\renewenvironment{figure}[1][]{\begin{suppdisplay}{figure}}{\end{suppdisplay}}
\renewenvironment{figure*}[1][]{\begin{suppdisplay}{figure}}{\end{suppdisplay}}
\newcommand{\suppwidepage}[1]{#1\par}
\setcounter{table}{0}
\setcounter{figure}{0}
\setcounter{equation}{0}
\renewcommand{\thetable}{S\arabic{table}}
\renewcommand{\thefigure}{S\arabic{figure}}
\renewcommand{\theequation}{S\arabic{equation}}
\renewcommand{\theHtable}{appendix.\arabic{table}}
\renewcommand{\theHfigure}{appendix.\arabic{figure}}
\renewcommand{\theHequation}{appendix.\arabic{equation}}

\suppwidepage{
\section{Calibrating deformable assets from real interactions}
\label{sec:appendix_assets}
We fit one material model per object and initialize each recording separately. Fitting clips inherit their source recording's split (Table~\ref{tab:appendix_asset_configuration}). Table~\ref{tab:e1_modeling} averages repeat predictions within recordings and pools the white and blue ropes.
\begin{table*}[t]
\centering\small
\caption{\textbf{Asset representations and assigned interaction splits.}}
\label{tab:appendix_asset_configuration}
\setlength{\tabcolsep}{7pt}
\begin{tabularx}{\linewidth}{@{}l>{\raggedright\arraybackslash}Xlll@{}}
\toprule
Asset & Simulator representation & Training & Validation & Held-out test \\
\midrule
White rope & 24-segment rod, length 721.8\,mm & 4 interactions & 1 interaction & 1 interaction \\
Blue rope & 24-segment rod, length 684.7\,mm & 4 interactions & 1 interaction & 1 interaction \\
Cloth & $21\times21$ sheet, 800 triangles & 4 interactions & 1 interaction & 1 interaction \\
Plush & 15,639 vertices, 62,125 tetrahedra & 4 interactions & 1 interaction & 1 interaction \\
\bottomrule
\end{tabularx}
\end{table*}

\begin{figure}
\centering
\includegraphics[width=.79\linewidth]{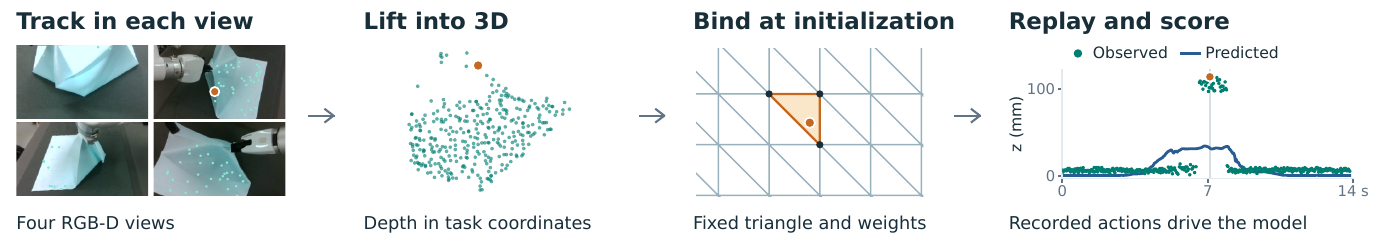}\par\smallskip
\includegraphics[width=.69\linewidth]{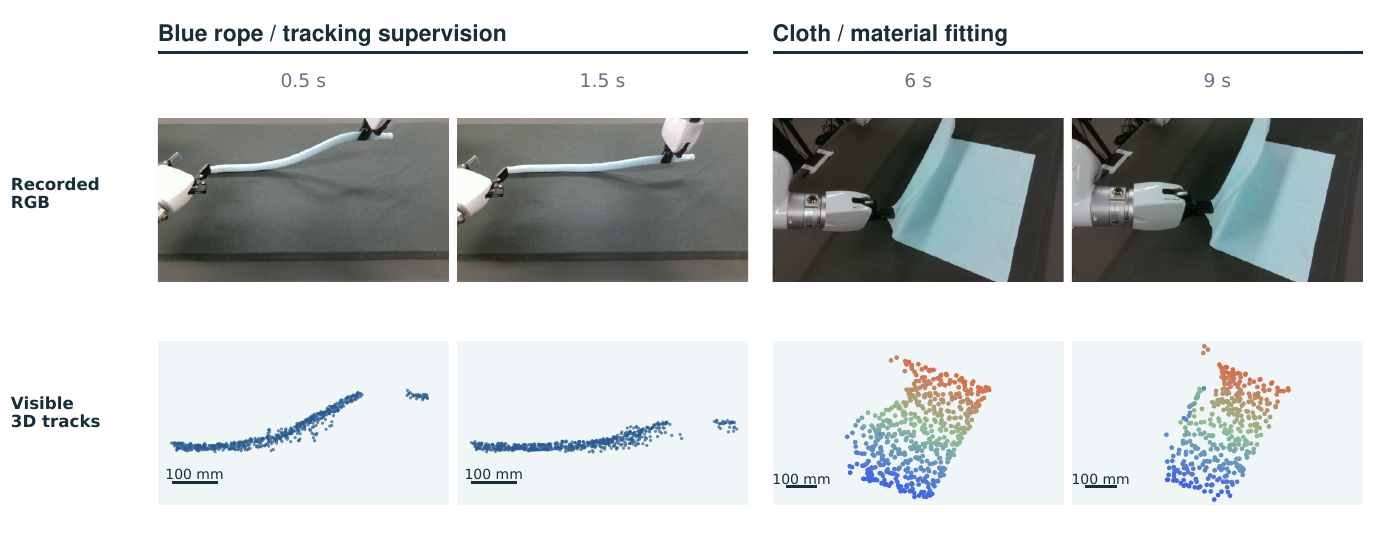}
\caption{\textbf{From image tracks to material motion.} The top row maps a tracked cloth point to a mesh triangle and compares its observed and predicted heights. Below, RGB frames and 3D tracks show a rope interaction and a cloth fitting clip. Colors identify cloth tracks across frames. Scale bars indicate 100\,mm.}
\label{fig:appendix_fitting_supervision}
\end{figure}
}
\paragraph{Reconstructing visible motion.}
Four RGB-D cameras record surface motion in sync with joint positions and gripper widths. SAM2 segments the object and grippers in each view, and CoTracker tracks image points. For point $p$ at pixel $\tilde u_{cpt}=(u,v,1)^\top$ in camera $c$ at time $t$, depth $d_{cpt}$ gives its task-frame position
\begin{equation}
 y_{cpt}=R_c\bigl(d_{cpt}K_c^{-1}\tilde u_{cpt}\bigr)+b_c .
\end{equation}
Independent calibration and a pad plane fitted to static depth determine $(K_c,R_c,b_c)$. Tracks retain their source view. We score visible samples inside the eroded mask at depths $0.2<d<1.5$\,m. For fixed-grasp cloth fitting, each grasp needed at least three nearby visible tracks in at least half the frames. We excluded clips with sustained drift relative to the gripper. The held-out cloth recording (EP18) failed the initial grasp registration check (102.94\,mm error, 45\,mm limit) and received no rollout score.

\paragraph{Tracking points on the simulated object.}
We measure rods in RGB-D, use a rectangular rest mesh for Cloth, and align a Meshy surface to the opening Plush frames before tetrahedralizing it with DiagGen. Each initially visible free point binds to rod segment $s$ at offset $\delta$ or to a triangle with barycentric weights $w_j$. Its predicted position is
\begin{equation}
 \hat y_{cpt} =
 \begin{cases}
    x_{s,t}+Q_{s,t}\delta, & \text{rod},\\
    \sum_{j=1}^{3}w_jx_{j,t}, & \text{sheet or plush}.
 \end{cases}
\end{equation}
Here $(x_{s,t},Q_{s,t})$ gives the segment pose and $x_{j,t}$ the triangle vertices. The same triangle identifies the cloth point throughout a fold (Fig.~\ref{fig:appendix_fitting_supervision}).

\suppwidepage{
\subsection{Fitting material and contact parameters}
\label{sec:appendix_e1}
\paragraph{Prediction from recorded actions.}
Opening observations initialize geometry, velocity, grasp and rod bending history. For Plush, a bounded adjustment of the initial volume accounts for gravity, support and grasp. Measured joints determine gripper poses by forward kinematics. Gripper commands and widths delimit each grasp. Newton predicts the rollout from these inputs. Later observations score it. On one cloth clip, initializing from four preceding frames reduced mean 3D error from 14.91 to 11.35\,mm with material, actions and scoring points fixed.

\paragraph{Calibration objective.}
The calibration loss balances frames and views within each interaction and weights interactions equally (Sec.~\ref{sec:assets}). We fit positions for rods and displacements from the aligned initial state for Cloth and Plush. With cloth material fixed, we selected cloth--pad friction ($\mu=0.90$) on the fitting clips and compared contact and solver settings on validation recording EP16 (Fig.~\ref{fig:appendix_material_search}).

\paragraph{Solver and cost.}
At 120\,Hz control, Newton VBD uses 16 substeps and 20 iterations for Rope, 32 and 15 for Cloth, and 64 and 30 for Plush. Preparation and calibration took about 24\,min for Rope and 10\,min for Cloth.

\begin{figure}
\centering
\includegraphics[width=.87\linewidth]{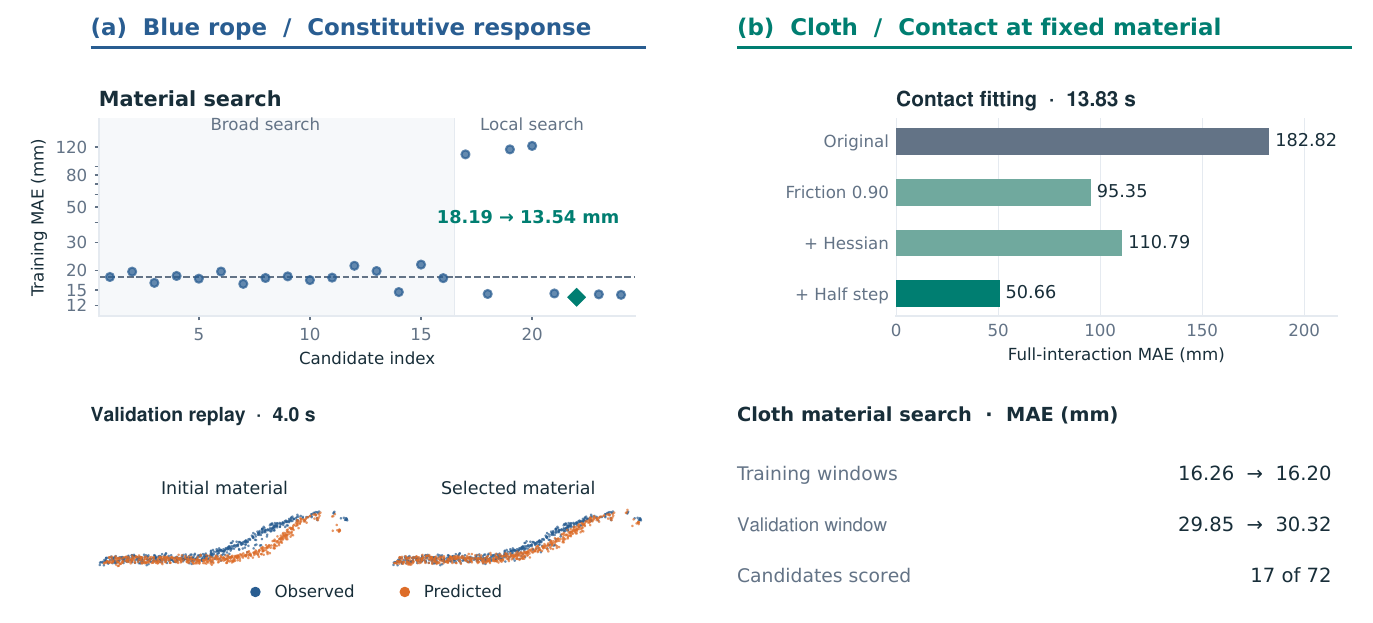}
\caption{\textbf{Material and contact calibration.} Panel (a) shows blue-rope training scores and validation overlays at 4.0\,s. On EP16, the contact ablation in (b) gives 50.66\,mm MAE for the refined configuration. The cross-method evaluation gives 39.48\,mm with common observation filtering (Table~\ref{tab:e1_modeling}). The last two settings in (b) fix cloth material, mesh, action and scoring points. One adds the zero-slip self-contact friction Hessian. The other also halves the Newton step at contact vertices.}
\label{fig:appendix_material_search}
\end{figure}

\begin{figure*}[t]
\centering
\includegraphics[width=.77\linewidth]{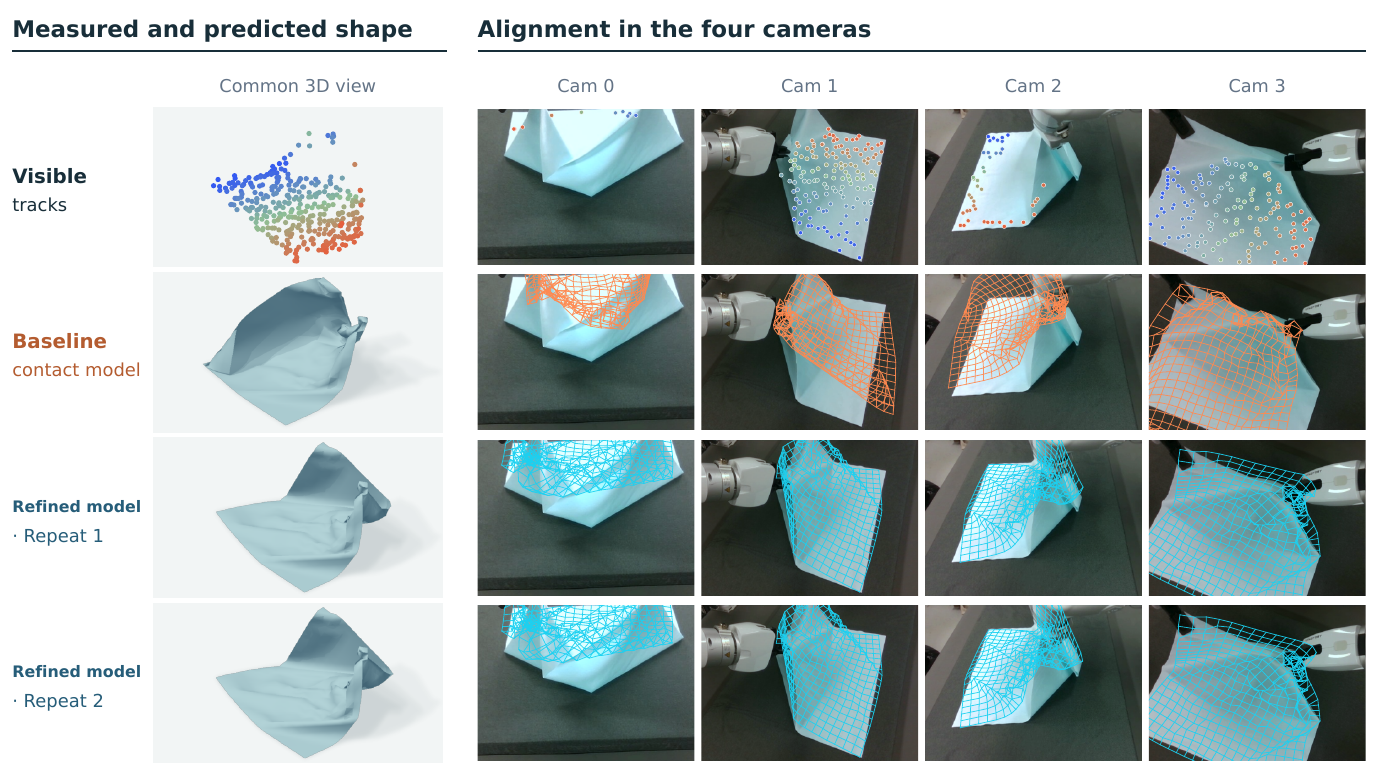}
\caption{\textbf{Cloth contact calibration on EP16.} At left, visible tracks and simulated surfaces share a scale. Each camera shows the initial fit (orange) and two refined-contact replays (blue) at the same crop and time.}
\label{fig:contact_alignment}
\end{figure*}

}
\paragraph{Evaluation metrics.}
MAE measures 3D error at corresponding visible free points. Chamfer distance (CD) averages the two directed mean nearest-neighbor distances. Late CD covers the final 30\% of the rollout. IoU measures silhouette overlap across four views.

\paragraph{Sensitivity to bending stiffness.}
With initial state and action fixed, we doubled bending stiffness. For moving points at least 100\,mm from the grasp and over 20\,mm above the support, predicted positions changed by 8.71\,mm on white rope and 3.04\,mm on blue rope. Default repeat differences were 0.00 and 0.36\,mm, respectively.
With all other settings fixed, material fitting reduces held-out tracking MAE from 16.66 to 10.12\,mm on the white rope and from 13.98 to 9.65\,mm on the blue rope.

\suppwidepage{
\subsection{Reconstruction examples and 4D coverage}
\label{sec:appendix_umbrella}
\begin{figure*}
\centering
\includegraphics[width=.92\linewidth]{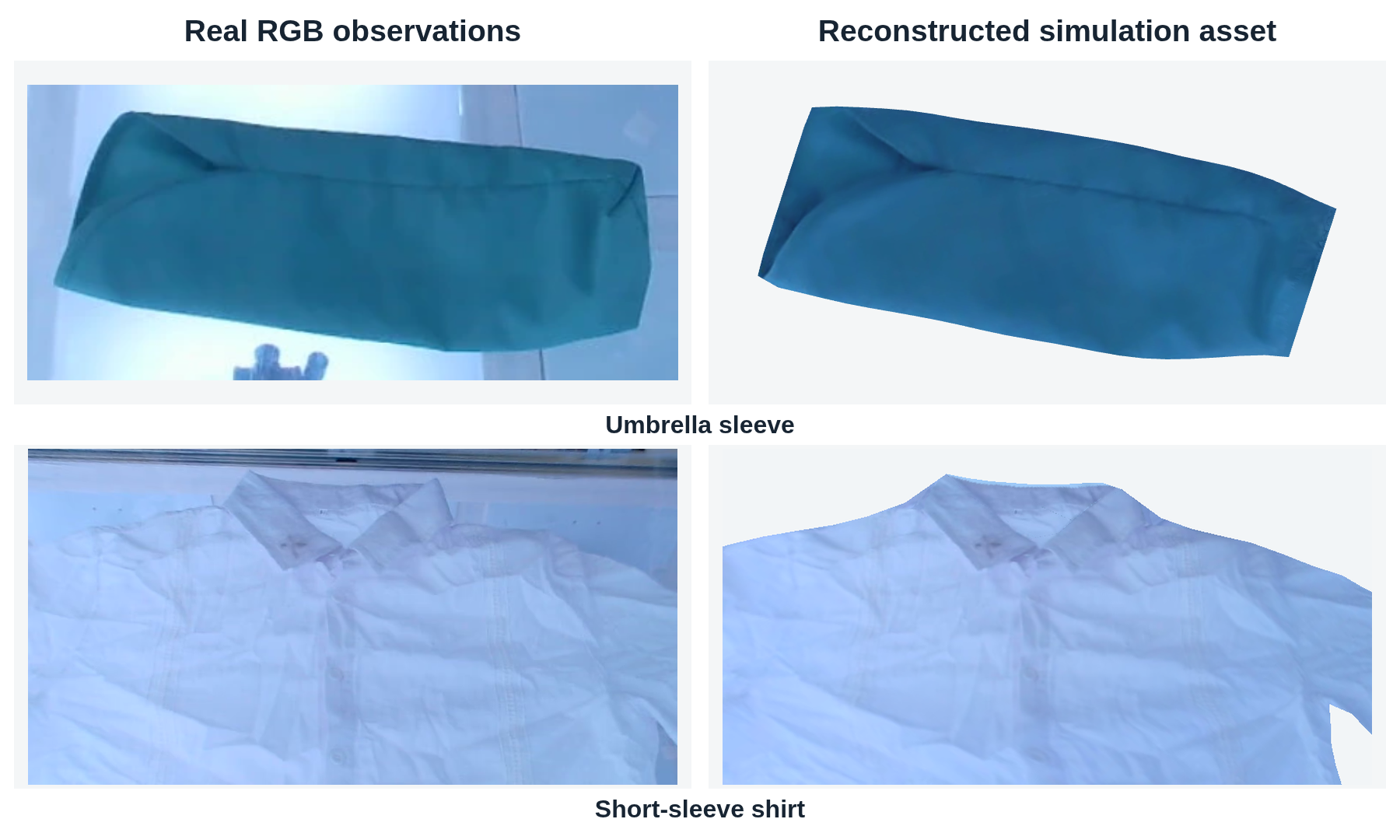}
\caption{\textbf{Reconstructed Deform360 garment assets.} Recorded RGB observations (left) and textured renders of the corresponding simulation assets (right). The umbrella sleeve retains two walls and a free rim. The shirt retains its neckline, two sleeve openings, and hem as free boundaries. The shirt render uses the same calibrated camera and observation pose as the recorded RGB frame.}
\label{fig:appendix_deform360_garments}
\end{figure*}
}

\paragraph{Open-rim umbrella sleeve.}
We construct the two walls of the Deform360 sleeve from metric observations and seam annotations, joining the sewn edges and retaining a free rim for manipulation. We keep this structure fixed during material identification. We fit material candidates on six recorded interactions (EP0, EP1, EP2, EP5, EP6, and EP7) and select a membrane with an in-plane stiffness of 2{,}000\,N/m on EP3 and EP8. We freeze the open-rim asset and replay measured gripper-pad motions on EP4 and EP9, which are held out from fitting and selection. We compare the predicted displacements of visible free points with the recorded displacements. The stationary baseline holds the same points at their initial positions.

\begin{table}
\centering\small
\caption{\textbf{Open-rim umbrella sleeve on held-out lifts.} Displacement errors (mm) on common visible free points.}
\label{tab:appendix_umbrella}
\begin{tabular*}{\linewidth}{@{\extracolsep{\fill}}lrr@{}}
\toprule
Model & EP4 & EP9 \\
\midrule
Stationary baseline & 43.5 & 51.5 \\
Calibrated open-rim sleeve & \textbf{14.7} & \textbf{26.2} \\
\bottomrule
\end{tabular*}
\end{table}

\paragraph{Complementary 4D observations.}
Material-point tracks measure the motion of corresponding points. Multi-view depth also samples the visible surface between tracks. For the plush monkey, we fused depth from four views into 10\,mm voxels at each sampled frame. Of the 248{,}602 visible surface voxel--frame pairs, the centroid lay more than 10\,mm from the nearest valid track at the same time in 64{,}844 pairs (26.1\%). In a separate four-object comparison, depth-checked MVTracker observations increased track coverage. CoTracker3 Online alone and the combined tracks selected the same material candidate for each object within its fixed candidate set.

\suppwidepage{
\section{Learning and evaluating policies in calibrated simulation}
\label{sec:appendix_policy}
R0 and R1 are the policies before and after adaptation to real feedback. For each frozen policy and both GaP baselines, Table~\ref{tab:e2_policy_full} pairs success rates from Table~\ref{tab:e2_policy} with settled errors.
\begin{table*}[!tp]
\centering\small
\caption{\textbf{Policy success and settled error in simulation.} Task columns give in-distribution (ID) success rates (SR, \%) and mean RMS error (mm) three seconds after release. RMS averages successful trials. For single-fold Cloth, R0 and R1 use physical completion (Sec.~\ref{sec:appendix_runtime}) across 13 observation-noise seeds at a fixed layout. Means weight tasks equally and give both out-of-distribution (OOD) shifts equal weight.}
\label{tab:e2_policy_full}
\setlength{\tabcolsep}{2pt}
\begin{tabular*}{\linewidth}{@{\extracolsep{\fill}}l*{6}{rr}@{}}
\toprule
& \multicolumn{2}{c}{Rope S} & \multicolumn{2}{c}{Routing} & \multicolumn{2}{c}{Cloth} & \multicolumn{2}{c}{Plush} & \multicolumn{2}{c}{ID mean} & \multicolumn{2}{c}{OOD mean} \\
\cmidrule(lr){2-3}\cmidrule(lr){4-5}\cmidrule(lr){6-7}\cmidrule(lr){8-9}\cmidrule(lr){10-11}\cmidrule(lr){12-13}
Method & SR & RMS & SR & RMS & SR & RMS & SR & RMS & SR & RMS & SR & RMS \\
\midrule
GaP + default & 100.0 & 10.96 & 61.5 & 32.12 & 76.9 & 17.42 & 84.6 & 35.80 & 80.8 & 24.07 & 47.1 & 25.57 \\
GaP + calibrated & 100.0 & 11.33 & 69.2 & 31.63 & 84.6 & 16.04 & 84.6 & 34.81 & 84.6 & 23.45 & 43.3 & 27.62 \\
\midrule
\rowcolor{black!4}Ours (R0) & 100.0 & 11.59 & 69.2 & 31.73 & 84.6 & 14.42 & 100.0 & 47.94 & 88.5 & 26.42 & 51.9 & 30.53 \\
\rowcolor{blue!5}Ours (R1) & 100.0 & 13.92 & 61.5 & 35.67 & 100.0 & 21.01 & 100.0 & 48.38 & 90.4 & 29.75 & 56.7 & 30.24 \\
\bottomrule
\end{tabular*}
\end{table*}

}
\subsection{Policy execution and selection}
\label{sec:appendix_agent_protocol}
\paragraph{Observations and actions.}
Routing selects an arm, grasp and target from the rope curve, pillar positions and gripper poses. The planner checks reachability and collisions. After each move, a fresh observation determines whether to advance or retry. Rope S estimates its curve from overhead RGB-D in simulation and calibrated views on hardware. Cloth and Plush fuse up to 6,000 surface points in 4\,mm voxels. Cloth uses the sheet boundary and fold goal to choose up to three actions. Plush selects a torso move or a limb tuck.

\paragraph{Using dynamics during rehearsal.}
\label{sec:appendix_dynamics_queries}
Between whole-task rehearsals, the agent uses episode feedback to edit skills, transitions, observation timing and recovery while its network weights stay fixed. In Routing, a blocked tail grasp led the agent to discover a new recovery branch (Sec.~\ref{sec:routing_graph_revision}). Separate rope experiments compared predicted lifts from a common prefix or used skill-level predictive control. The deployed Cloth and Plush policies act on observed geometry.

\paragraph{Program selection.}
During fixed-model training for Rope S, Routing and single-fold Cloth, we rehearsed an initial program and three revisions on disjoint batches of 3, 3, 3 and 4 conditions. Revisions used only training records and keyframes. We selected the program with the highest training success rate, breaking ties in favor of the later revision, then evaluated it on five validation conditions. Original GaP constructed its own starting graphs.

\subsection{Generalization across test conditions}
\label{sec:appendix_e2}
Each frozen program faces 13 conditions per task and split. ID tests use task-specific nominal white rods for Rope S and Routing (bend stiffness 0.0025), the nominal single-fold sheet and the 30\,kPa plush solid. OOD tests vary the initial state or layout, or use the material prescribed for each dynamics shift. Section~\ref{sec:appendix_e3} gives the R1 rehearsal models.
\begin{table}[h]
\centering\small
\caption{\textbf{R1 under state/layout and dynamics shifts.} SR is the percentage of 13 trials completed per task and shift. RMS is the mean settled error (mm) over completed trials.}
\label{tab:r1_generalization}
\setlength{\tabcolsep}{3pt}
\begin{tabular*}{\linewidth}{@{\extracolsep{\fill}}lrrrr@{}}
\toprule
& \multicolumn{2}{c}{State/layout} & \multicolumn{2}{c}{Dynamics} \\
\cmidrule(lr){2-3}\cmidrule(lr){4-5}
Task & SR & RMS & SR & RMS \\
\midrule
Rope S  & 46.2 & 14.98 & 100.0 & 15.25 \\
Routing &  7.7 & 37.13 &  30.8 & 35.63 \\
Cloth   & 69.2 & 17.22 &  92.3 & 17.42 \\
Plush   &  7.7 & 55.96 & 100.0 & 48.31 \\
\bottomrule
\end{tabular*}
\end{table}

\paragraph{Task-level outcomes.}
R0 and calibrated GaP completed equal numbers of ID trials on Rope S, Routing and Cloth. On Plush, R0 used a previously trained program and completed $13/13$, compared with $11/13$ for calibrated GaP. R1 completed $17/52$ state/layout trials and $42/52$ dynamics trials (Table~\ref{tab:r1_generalization}). The difference was largest for Plush, with one success under state/layout shifts and 13 under dynamics shifts.

\paragraph{Effect of structured dynamics feedback.}
\label{sec:appendix_matched_protocol}
In this matched study, both learners start with the same graph, asset, skills, training conditions, allowed edits, and selection rule. They share the first three rehearsals and receive commands, task outcomes, and execution errors. Full feedback adds per-skill motion summaries and measurements after settling (Sec.~\ref{sec:graph}). We test the resulting graphs on the same 13 ID starts per task, separately from the 16-layout study in Table~\ref{tab:routing_iteration}.

\begin{table}[tb]
\centering\small
\caption{\textbf{Effect of structured dynamics feedback.} Both settings retain task and execution feedback. SR (\%) measures success; RMS (mm) averages successful episodes.}
\label{tab:matched_feedback}
\setlength{\tabcolsep}{2.5pt}
\renewcommand{\arraystretch}{1.12}
\begin{tabular*}{\columnwidth}{@{\extracolsep{\fill}}lcccc@{}}
\toprule
& \multicolumn{2}{c}{\textbf{Routing}} & \multicolumn{2}{c}{\textbf{Cloth}} \\
\cmidrule(lr){2-3}\cmidrule(lr){4-5}
Feedback & SR $\uparrow$ & RMS $\downarrow$ & SR $\uparrow$ & RMS $\downarrow$ \\
\midrule
\shortstack[l]{Without dynamics\\summaries} & 38.5 & 33.39 & \textbf{100.0} & 13.54 \\
\rowcolor{black!4}
\textbf{Full feedback} & \textbf{46.2} & \textbf{29.94} & \textbf{100.0} & \textbf{12.32} \\
\bottomrule
\end{tabular*}
\end{table}

On Routing, full feedback raises completions from five to six (Table~\ref{tab:matched_feedback}). On all five starts that both programs complete, settled root-mean-square (RMS) error decreases, with the mean falling from 33.39 to 29.77\,mm. Including the sixth completion gives 29.94\,mm. On Cloth, both programs complete all 13 folds. The revised program bounds its placement correction. Mean settled RMS falls from 13.54 to 12.32\,mm, with lower error on six starts and higher error on seven.

\suppwidepage{
\subsection{Task criteria and baseline protocols}
\label{sec:appendix_runtime}
\begin{figure}
\centering
\includegraphics[width=.93\linewidth]{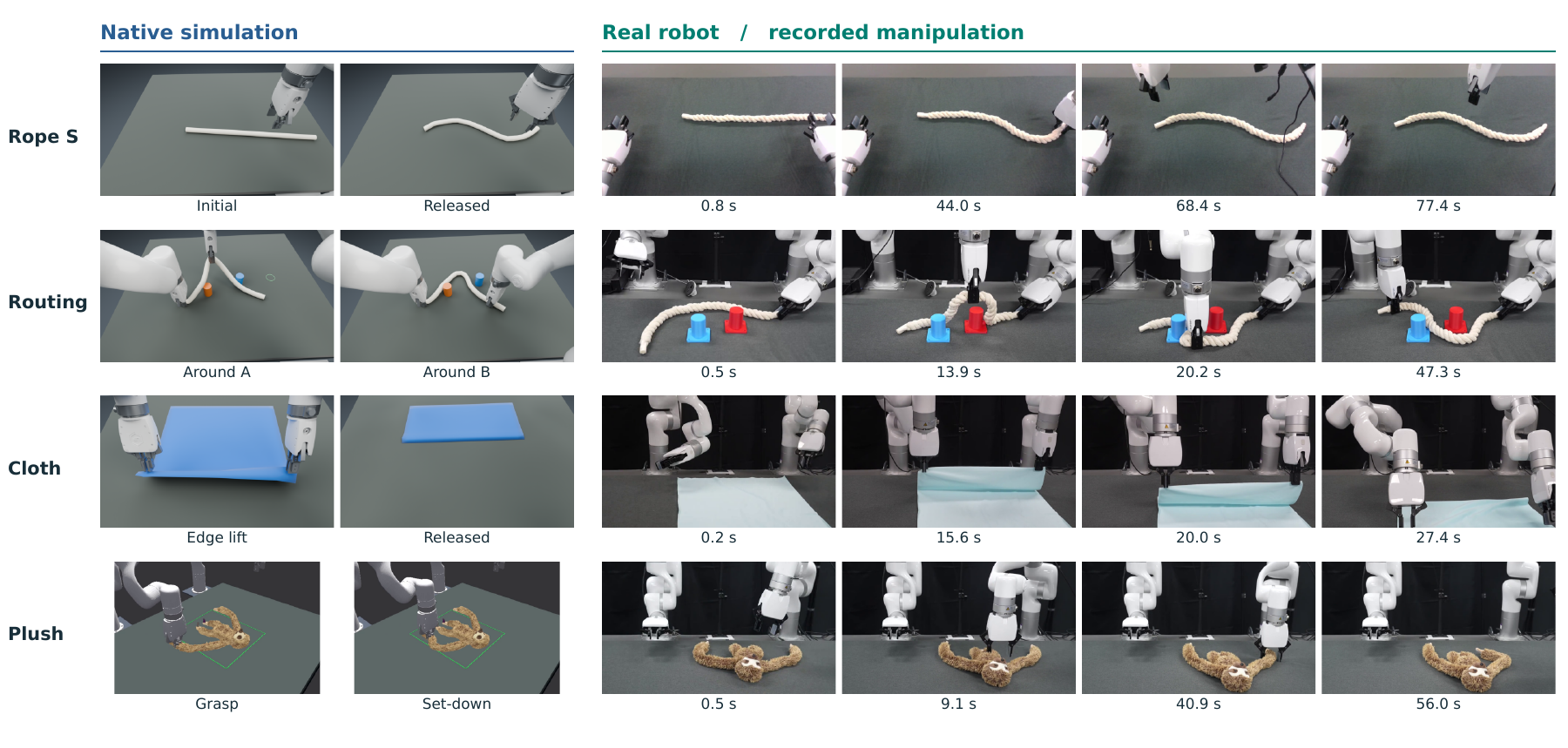}
\caption{\textbf{Task execution in simulation and on hardware.} Rope S, Routing and Cloth reach their simulated goals. For Plush, 99.61\% of vertices settle inside the $38\times33$\,cm frame. The hardware panels show four frames per recording. Rope S shows a scored completion. The other three illustrate executions outside the trials counted in Fig.~\ref{fig:real_world_results}.}
\label{fig:appendix_four_tasks}
\end{figure}
}
\paragraph{Completion criteria.}
We apply the same task-specific completion criteria to all methods. These criteria also apply to trials with rejected commands.

\emph{Rope S.} At termination and three seconds after release, RMS, 95th-percentile and endpoint errors must be within 30, 50 and 50\,mm, respectively, and height below 40\,mm.
\emph{Routing.} The rope must cross once on the prescribed side of each pillar, finish without self-intersection and meet the pillar height limit. The main evaluation requires endpoint error at most 40\,mm. The separate ablation in Table~\ref{tab:routing_iteration} requires planar tip error at most 25\,mm and tip height below 40\,mm. At 0.5, 1 and 3\,s after release, the left gripper must hold the rope and the right must have released it.

\emph{Cloth.} We count a fold when the episode finishes with an autonomous release and meets both shape thresholds. At termination and three seconds after release, the cloth must be free, with RMS and 95th-percentile errors within 40 and 70\,mm, respectively. R0 met this criterion on $11/13$ ID folds and R1 on $13/13$.
\emph{Plush.} All six methods used a 20\,mm gripper--pad penetration limit in every ID trial. Completion requires release, 3D overflow beyond the frame of at most 20\,mm and torso drift of at most 30\,mm at termination and after settling.

\paragraph{Effect of the sheet on fold rehearsal.}
On three matched training starts, the initial policy completed two folds on each sheet. The program with bounded placement corrections completed all three and was selected on both sheets. Its mean settled RMS was 26.03\,mm on the nominal sheet and 5.26\,mm on the fitted sheet.

\paragraph{Imitation learning.}
From RGB-D and robot state at 12\,Hz, ACT predicts 20 steps of 16 joint and gripper-aperture targets with a ResNet-18 CVAE. Rope S uses three views and the other tasks four. Each task supplies 13 training and five validation trajectories. All 18 succeeded for Rope S, Routing and Cloth. Plush had eight training and three validation successes. The initial Routing and single-fold programs supplied their respective demonstrations. We normalized on the training set, trained for 100 epochs in batches of 16 and selected the checkpoint with minimum validation loss.

\paragraph{Planning and graph baselines.}
Physics MPPI predicts one skill ahead in two simulation worlds, weights perturbations at temperature 0.1, executes the combined command and re-observes. For Cloth, it initializes the action from geometry and makes up to three attempts. Original GaP receives outcomes and state or relation summaries. Both Original GaP and AOE used GPT-6 Astra~\cite{gpt6astra} to revise their policy graphs.

\suppwidepage{
\section{Updating models and policies from real feedback}
\label{sec:appendix_e3}
\subsection{Decision-oriented dynamics refinement for executable deformable manipulation policies}
We used recorded robot actions to test how well each model predicted the deformation relevant to the next policy decision. For R1 rehearsal, Routing and Rope S shared the updated white rod, Plush used the updated solid, and Cloth retained the contact-refined reference sheet (Table~\ref{tab:model_response}).

\begin{table*}
\centering\small
\caption{\textbf{Physical models used for R1 rehearsal.} Entries give reference and candidate MAE (mm) for the task feature before and after the action and for its signed change (response).}
\label{tab:model_response}
\setlength{\tabcolsep}{4pt}
\begin{tabular*}{\linewidth}{@{\extracolsep{\fill}}lllrrr@{}}
\toprule
Task & R1 rehearsal model & Recorded actions & Pre-action & Post-action & Response \\
\midrule
Routing & Updated white rod & Stages at A and B & $8.15\to8.15$ & $16.49\to13.29$ & $10.24\to6.44$ \\
Rope S & Updated white rod & Actions 0, 2 and 4 & $6.27\to6.27$ & $9.08\to8.63$ & $5.69\to5.06$ \\
Cloth & Reference sheet & One fold & $12.36\to12.36$ & $14.51\to12.94$ & $10.07\to6.29$ \\
Plush & Updated solid & Two actions in one trial & $17.37\to17.68$ & $15.82\to16.27$ & $6.14\to5.88$ \\
\bottomrule
\end{tabular*}
\end{table*}

\paragraph{Cloth and Plush.}
For Cloth, the candidate reduced response MAE on one fold from 10.07 to 6.29\,mm, yet its surface MAE over the full EP16 recording reached 119.01\,mm versus 39.48\,mm for the reference. We kept the reference sheet and revised the policy's placement and release bounds. For Plush, the updated solid slightly improved the predicted response across two actions despite higher endpoint errors. We used it to rehearse the revised torso and limb priorities.

\paragraph{Routing and Rope S.}
With the revised Routing graph, the updated rod predicted that the rope would clear pillar~A on start~1 (Fig.~\ref{fig:routing_paired_terminal}), raising completions from one to two on three paired starts (Table~\ref{tab:routing_model_policy}). On Rope S, both graphs completed all three starts with either rod.

\begin{table}
\centering\small
\caption{\textbf{Routing on three paired development starts.} Entries give terminal tip error (mm). Bold marks a completed route under the criteria in Sec.~\ref{sec:appendix_runtime}.}
\label{tab:routing_model_policy}
\setlength{\tabcolsep}{2pt}
\begin{tabular*}{.7\linewidth}{@{\extracolsep{\fill}}lrrrr@{}}
\toprule
& \multicolumn{2}{c}{Initial graph} & \multicolumn{2}{c}{Revised graph} \\
\cmidrule(lr){2-3}\cmidrule(lr){4-5}
Start & Reference & Updated & Reference & Updated \\
\midrule
1 & 290.09 & 279.74 & 33.37 & \textbf{23.59} \\
2 & 184.51 & 187.52 & \textbf{17.84} & \textbf{11.59} \\
3 & 182.86 & 186.44 & 187.63 & 214.18 \\
\midrule
Completed & $0/3$ & $0/3$ & $1/3$ & $2/3$ \\
\bottomrule
\end{tabular*}
\end{table}

\paragraph{White-rod configurations.}
The white-rod bending stiffness in solver units was 0.00125 for the reconstruction reference, 0.00250 for the Routing reference and 0.016812 for the updated rod shared by both tasks. In paired Routing rehearsal, the update also changed bending damping from 0.001 to 0.001491 and the Dahl hysteresis parameters $(\epsilon_{\max},\tau)$ from $(8,0.040)$ to $(0.56359,0.009156)$.

\begin{figure*}
\centering
\begin{minipage}[t]{.25\linewidth}\centering
\includegraphics[width=\linewidth]{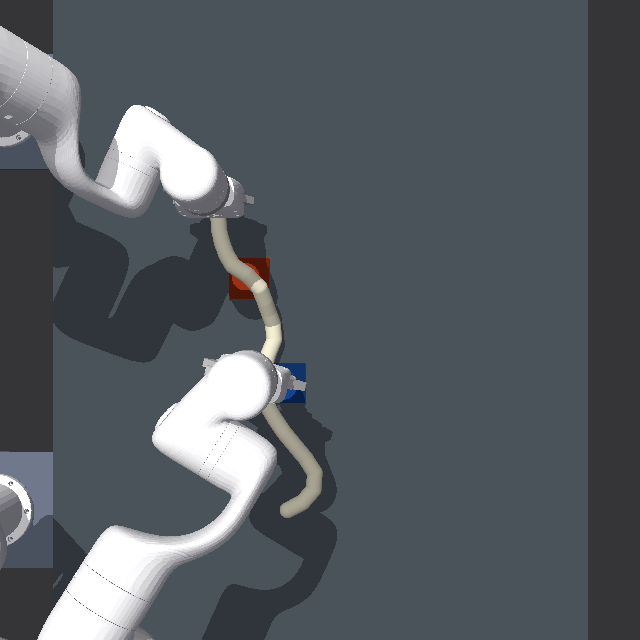}\\[-1pt]
{\small Reference rod}
\end{minipage}\hspace{.025\linewidth}
\begin{minipage}[t]{.25\linewidth}\centering
\includegraphics[width=\linewidth]{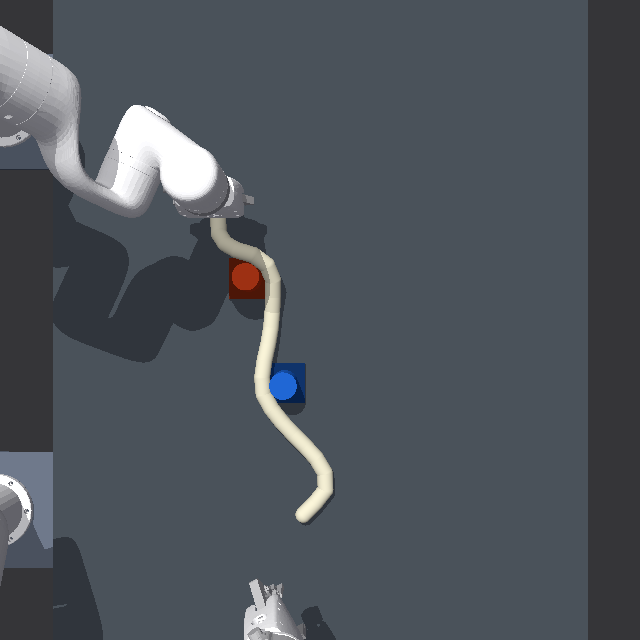}\\[-1pt]
{\small Updated rod}
\end{minipage}
\caption{\textbf{The start on which the rod changed the Routing outcome.} With the revised graph on start~1, both runs met the 40\,mm tip tolerance and passed pillar~B. At pillar~A the signed margin was $-28.98$\,mm with the reference rod and $+5.69$\,mm with the updated rod. Only the latter passed the required crossing.}
\label{fig:routing_paired_terminal}
\end{figure*}
}
\paragraph{Rope reconstruction.}
Default Rope had an Evaluation CD of 10.83\,mm in Table~\ref{tab:e1_modeling}. Replacing only the white reference rod reduced pooled CD from 9.75 to 9.67\,mm but raised pooled MAE from 12.90 to 13.57\,mm.

\paragraph{Evaluation conditions.}
We used separate Rope S and Routing recordings for the material search and froze the updated rod before evaluation on historical EP5. Table~\ref{tab:e2_policy} tests the frozen ID policies on the nominal task rods (Sec.~\ref{sec:appendix_e2}).

\suppwidepage{
\subsection{Middle Regrasp in simulation and on the robot}
\label{sec:routing_graph_revision}
After the wrap around A, the planned tail grasp lay 46.66\,mm from the center of B, inside the 57\,mm hand exclusion radius. Collision checking rejected both wrist orientations. The agent proposed the \emph{Middle Regrasp} strategy to recover the tail and added it as a conditional branch in the R1 Routing policy.

\paragraph{Recovering access to the tail.}
When the tail grasp is blocked, the policy grasps a visible middle segment and shifts the tail away from B while preserving the wrap at A. It then releases the rope and observes it again. If the tail is accessible, the policy grasps it and continues around B. Otherwise, it repeats the preparation move.

\begin{figure*}
\centering
{\small\bfseries Middle Regrasp in Simulation\par}
\includegraphics[width=.93\linewidth]{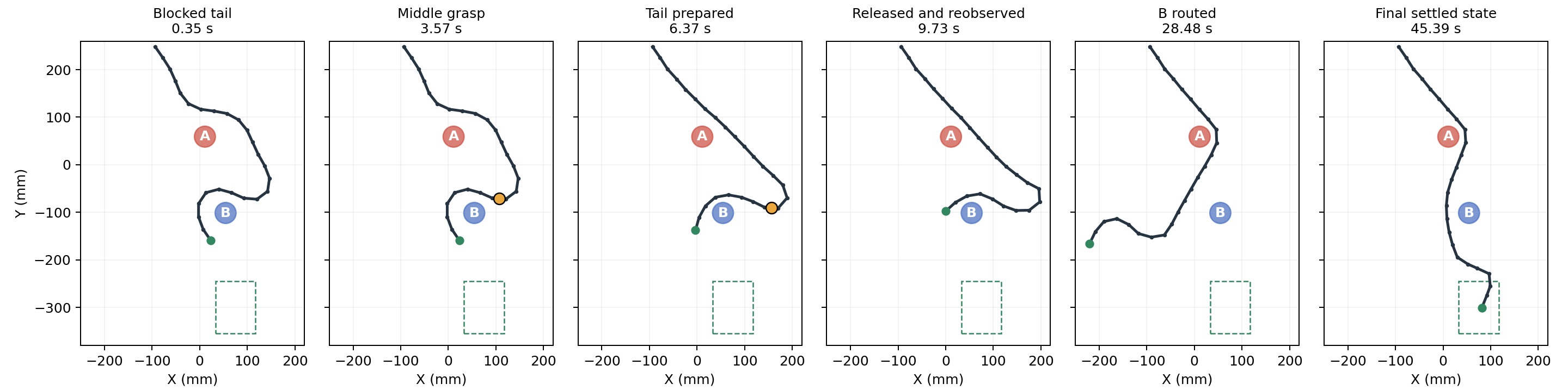}\par
{\footnotesize Material parameters and the left grasp remain fixed. Yellow marks the right grasp. The final tip error is 6.45\,mm.\par}
\caption{\textbf{Middle Regrasp during the simulated continuation in Fig.~\ref{fig:feedback_repair}(c).} The R1 policy repositions the tail, releases the rope and checks access before grasping near B. The settled tip error for this training start was 6.45\,mm.}
\label{fig:routing_training_continuation}
\end{figure*}

\paragraph{When the program uses the branch.}
The recorded and inward-shifted post-A training starts used one and two middle regrasps, respectively. On held-out starts from the same recorded scene, both full routes finished without a middle regrasp. The post-A continuation used one (1.51\,mm tip error). All three passed the checks at 0.5, 1 and 3\,s after release.

\begin{figure}[!ht]
\centering
\includegraphics[width=.81\linewidth]{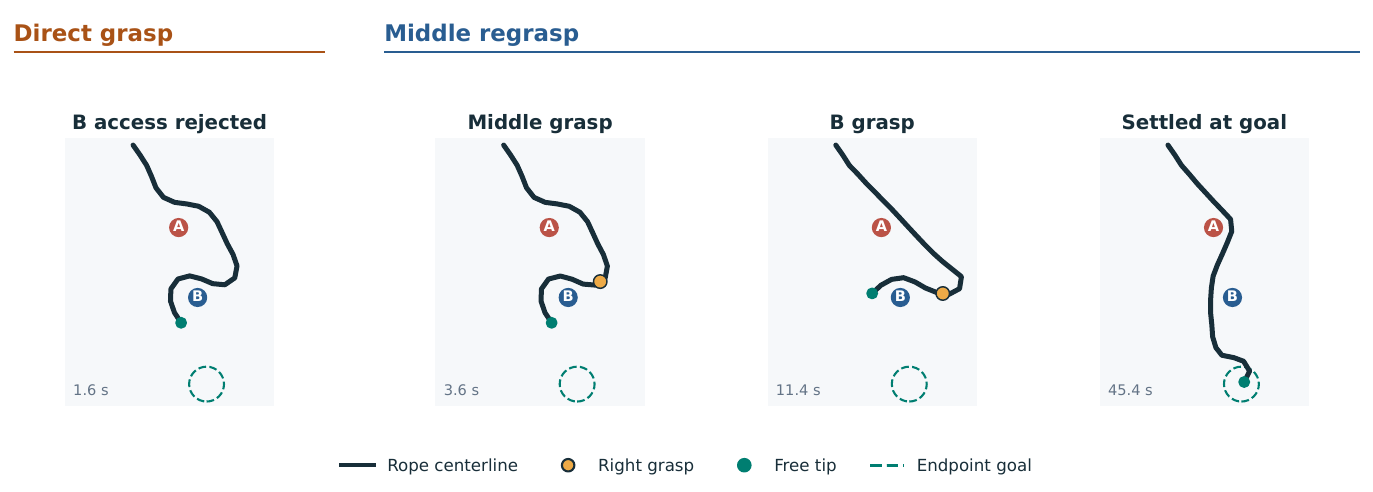}
\caption{\textbf{Tail recovery on one obstructed simulation start.}
With the tail shifted 8\,mm inward after the wrap at A, direct grasp finds no feasible approach near B. Middle regrasp brings the tail within reach, and the revised policy completes this route with 8.02\,mm settled tip error.}
\label{fig:appendix_policy_simulation}
\end{figure}

}
\paragraph{Grasp access and route completion.}
A separate ablation compared direct grasp and middle regrasp on three obstructed starts. Direct grasp never acquired the tail. Middle regrasp recovered it on all three and completed the route on the inward-shifted start (Fig.~\ref{fig:appendix_policy_simulation}). The other two exceeded the 5\,mm gap limit at final placement. Both policies also completed a full-task start without using the branch.

\paragraph{Transfer of the revised policy.}
Figure~\ref{fig:feedback_repair}(c) shows the R1 Routing policy in simulation. Figure~\ref{fig:feedback_repair}(d) shows the final configuration after the robot executed that same policy. On hardware, Middle Regrasp preserved the wrap at A and brought the tail within reach for the grasp near B. Across hardware trials separate from adaptation, R0 completed $8/13$ routes and R1 completed $11/13$. On the frozen ID simulation tests, they completed $9/13$ and $8/13$, respectively.

Rope S added goal and release checks, Cloth bounded placement and release clearance, and Plush revised torso and limb priorities. Hardware completions rose from $36/52$ to $44/52$ overall, with Plush declining from $12/13$ to $11/13$ (Fig.~\ref{fig:real_world_results}). Simulation totals rose from $46/52$ to $47/52$ ID and from $54/104$ to $59/104$ OOD.

\subsection{Effect of policy feedback on white-rope model selection}
\label{sec:policy_guided_selection}
In a separate white-rope experiment, we tested whether policy-guided weighting changes which model minimizes the full fitting objective (Sec.~\ref{sec:adaptation}). We rescored 14 replays across seven candidate models, varying only the weights on the two clearance windows.

\paragraph{Deriving the weights.}
After lowering the rope at pillar~A, the agent compared two continuations from the same saved state on each of three development layouts. Checking the route immediately succeeded on all three, while dragging the rope further failed on all three. For the clearing action, the saved states needed for a paired comparison were unavailable. With $N=3$, we therefore obtained
\[
\alpha_{\mathrm{lower}}=1+\frac{3}{3}=2,\qquad
\alpha_{\mathrm{clear}}=1+\frac{0}{3}=1.
\]
We fixed these weights across all seven candidates.

\begin{table}
\centering\small
\caption{\textbf{White-rope model selection under two weighting schemes.} The two rows show the models selected from the same seven candidates. Each model is scored under both objectives. Bold marks the lower value in each column.}
\label{tab:white_rope_weighting}
\setlength{\tabcolsep}{4pt}
\renewcommand{\arraystretch}{1.12}
\begin{tabular*}{\linewidth}{@{\extracolsep{\fill}}lcccc@{}}
\toprule
& \multicolumn{2}{c}{Response error (mm) $\downarrow$} & \multicolumn{2}{c}{Full objective $\downarrow$} \\
\cmidrule(lr){2-3}\cmidrule(lr){4-5}
Model selected by & Clearing & Lowering & Equal weights & Policy-guided weights \\
\midrule
Equal weights & \textbf{22.216} & 1.760 & \textbf{28.645} & 27.509 \\
Policy-guided weights & 23.457 & \textbf{0.172} & 28.663 & \textbf{27.369} \\
\bottomrule
\end{tabular*}
\end{table}

\paragraph{Change in model selection.}
Giving the lowering response twice the weight of the clearing response reversed the ranking of the two models under the full objective (Table~\ref{tab:white_rope_weighting}). The selected model reduced the error for lowering from 1.760 to 0.172\,mm while increasing the error for clearing from 22.216 to 23.457\,mm.

\end{document}